\documentclass[10pt,twocolumn,letterpaper]{article}

\usepackage[utf8]{inputenc}
\usepackage[T1]{fontenc}
\usepackage{amsmath}
\usepackage{amssymb}
\usepackage{booktabs}
\usepackage{arxivtwocolumn}
\usepackage{bm}
\usepackage{graphicx}
\usepackage{array}
\usepackage{tabularx}
\usepackage{placeins}
\usepackage{balance}
\usepackage[hyphens]{url}
\usepackage[numbers,sort&compress]{natbib}
\usepackage[colorlinks=true,linkcolor=link,citecolor=link,urlcolor=link]{hyperref}
\usepackage{doi}
\newcommand{\GRUDAug}{\mbox{GRU-D+Aug}}
\renewcommand{\shorttitle}{Stress testing clinical prediction models under missing data}
\title{Stress testing clinical time-series prediction models\\ under missing data: retained discrimination\\ does not ensure reliable risk probabilities}
\authors{Md Saiful Arefin\textsuperscript{1,*}, S M Asiful Islam Saky\textsuperscript{2} and Mohammad Saiful Islam\textsuperscript{1}}
\affils{\textsuperscript{1}\,School of Computer Science and Informatics, Albukhary International University, Jalan Tun Abdul Razak, 05200 Alor Setar, Kedah, Malaysia\\
\textsuperscript{2}\,Lee Kong Chian Faculty of Engineering and Science, Universiti Tunku Abdul Rahman, Bandar Sungai Long, 43000 Selangor, Malaysia}
\correspondence{\textsuperscript{*}\,Corresponding author:\\ \href{mailto:mohammadsaifularefin@gmail.com}{mohammadsaifularefin\\@gmail.com}}
\keywordlist{Clinical prediction models\\Missing data\\Missingness shift\\Robustness evaluation\\Stress testing\\Calibration\\Electronic health records\\Irregularly sampled time series\\Intensive care}
\abstracttext{After deployment, deep learning risk models using electronic health record (EHR) time series may stop receiving laboratory panels, periods of monitoring or entire variables. Clean test performance does not show whether a frozen pipeline still ranks patients well or gives reliable risk probabilities. We present a pipeline-agnostic stress-testing protocol for such missingness shifts. Five removal-only operators delete recorded measurements over prespecified severity grids, the realized removal fraction is recorded, and models, calibrators and scenarios remain fixed. We evaluated ten pipelines on two intensive care tasks, future sepsis (PhysioNet 2019 Challenge) and in-hospital mortality (eICU Collaborative Research Database), with five retraining replicates. At similar removal fractions, losing whole variables reduced the area under the precision--recall curve (AUPRC) more than losing individual entries for every pipeline on both tasks. Training with simulated measurement loss increased the mean-stress AUPRC of the missingness-aware GRU-D network by 0.0097 for sepsis and 0.0398 for mortality, in all five replicates. Without post-hoc calibration, every pipeline had worse log loss than a prevalence-only reference even on clean data, consistent with class-weighted training. Platt scaling fitted on clean data improved probability quality, yet at 90\% variable removal the replicate-mean log loss of all ten pipelines exceeded the reference on both tasks, in one case marginally, while AUPRC remained above the prevalence. We recommend that robustness evaluations report severity profiles by loss mechanism, realized removal, worst-case conditions and probability metrics against a reference. All perturbations were synthetic; real-world shifts and clinical utility require separate validation.}

\hypersetup{
pdftitle={Stress testing clinical time-series prediction models under missing data: retained discrimination does not ensure reliable risk probabilities},
pdfauthor={Md Saiful Arefin, S M Asiful Islam Saky, Mohammad Saiful Islam},
pdfkeywords={Clinical prediction models, Missing data, Missingness shift, Robustness evaluation, Stress testing, Calibration, Electronic health records, Irregularly sampled time series, Intensive care},
}

\begin{document}
\frontmatter

\section{Introduction}
\label{sec:introduction}

A clinical risk model is trained on data produced by a particular measurement process. In an intensive care unit (ICU), that process determines which laboratory tests are ordered, how often vital signs are charted and which variables are recorded at all \cite{Agniel2018Biases,Xie2022TemporalEHR}. After deployment, a laboratory panel may become unavailable, a monitoring interface may stop transmitting a group of signals, or documentation may lapse for several hours, and the unchanged model then receives less information than it did during development. A change in the probability that values are missing is called a missingness shift \cite{Zhou2023MissingnessShift,Rockenschaub2024MissingnessShift}. It is one form of dataset shift, a recognized source of risk for clinical AI \cite{Finlayson2021DatasetShift,Wiens2019DoNoHarm}, and performance on an unperturbed test set does not show how well a model tolerates it.

Two properties of a risk model are at stake. Discrimination describes whether patients who experience the outcome are ranked above those who do not. Probability reliability concerns whether a predicted risk of, for example, 20\% corresponds to an event frequency near 20\%. The two need not deteriorate together \cite{VanCalster2019Calibration,SilvaFilho2023Calibration}, and calibration fitted under one data distribution may fail under another \cite{Ovadia2019Uncertainty}. Systems that use predicted risks to trigger alerts or define risk strata need both.

Research on incomplete clinical time series has mainly addressed how to learn from irregular observations \cite{Che2018GRUD,Du2023SAITS,Zhang2022RAINDROP}. Evaluations of robustness to missing data have hidden whole variables and reported discrimination only \cite{Zhang2022RAINDROP,Li2023ViTST}, varied the mechanism and proportion of simulated missingness \cite{Digitale2025Missingness}, or degraded pre-imputed tabular predictors along several data-quality dimensions \cite{IdrisPacha2026DataQuality}. There is little guidance on how a developer should test a frozen time-series pipeline when both the amount and the structure of its input may change. Such a test should distinguish the loss of individual observations from the loss of whole variables or measurement groups, compare pipelines whose probability mappings differ, and show whether a calibrator fitted on clean data remains reliable when measurements are removed. It should also show whether training with simulated loss helps when the architecture is fixed, and whether conclusions depend on how results are summarized.

We present a pipeline-agnostic stress-testing protocol that treats the input adapter, trained predictor and probability mapping as one fixed object. We apply the protocol to ten pipelines on two ICU prediction tasks and ask four questions: whether degradation depends on the mechanism of loss beyond the amount removed (RQ1); whether exposure to measurement loss during training improves discrimination under stress when the architecture is held fixed (RQ2); whether discrimination under stress indicates probability quality under stress (RQ3); and whether clean, mean-stress, worst-case and degradation summaries lead to the same conclusions (RQ4). Our contributions are (i) the protocol, which compares structural units of loss at measured removal fractions under fixed locking rules; (ii) a reliability profile that reads discrimination and probability quality against a prevalence-only reference, both in each pipeline's native pathway and under a common calibration map; and (iii) evidence from ten pipelines, two ICU tasks and five replicates. We do not propose a new predictive architecture. The tests isolate sensitivity to unavailable recorded information and do not estimate performance under a particular real-world outage.

\section{Related work}
\label{sec:related}

\subsection{Learning from irregular clinical time series}

Electronic health record (EHR) time series are irregularly sampled and contain missing values \cite{Xie2022TemporalEHR,Sun2026IrregularMedicalTS}. \mbox{GRU-D} feeds the observation mask and the time since the last observation into recurrent prediction through learnable decay \cite{Che2018GRUD}. SAITS imputes missing values with self-attention \cite{Du2023SAITS}, and imputation methods for health data have been reviewed extensively \cite{Liu2023MissingValuesReview,Ren2024MissingEHR}. Other approaches use sensor-dependency graphs (RAINDROP) \cite{Zhang2022RAINDROP}, attention adapted to irregular inputs \cite{Wei2023CoFormer,Zhang2023Warpformer}, self-supervised pre-training (PrimeNet) \cite{Chowdhury2023PrimeNet}, images processed by a vision Transformer (ViTST) \cite{Li2023ViTST} and graph-based forecasting \cite{Yalavarthi2024GraFITi}. RAINDROP and ViTST were also tested with selected variables hidden at validation or test time, which shows that whole-variable loss can matter.

\subsection{Missingness and missingness shift in EHR prediction}

Measurement in EHRs reflects clinical suspicion and care processes, so the timing and presence of a test may carry outcome information \cite{Agniel2018Biases}. Missingness indicators can therefore aid prediction even where the same treatment of missing data would be unsuitable for inference \cite{Sperrin2020MissingPrediction}, and simple imputation with indicators can be competitive when missingness is high \cite{Ferri2023ExtremeMissing}. Observation patterns differ across patient groups \cite{Getzen2023MissingnessEquity}, structured and sporadic missingness may need different handling \cite{Tan2025StructuredMissingness,Mitra2023StructuredMissingness}, and guidance for EHR prediction calls for explicit treatment of both systematic and nonsystematic missingness \cite{Lin2025MissingnessPrediction}. In a paediatric ICU, the amount of missingness affected performance more than its classical mechanism \cite{Digitale2025Missingness}.

Handling recommended for model development may be unsuitable when data can be missing at deployment \cite{Sisk2023MissingIndicators}. Domain adaptation has been formalized for missingness shift \cite{Zhou2023MissingnessShift}, methods for missing covariates differ in the shifts to which they are robust \cite{Rockenschaub2024MissingnessShift}, and the observation process has been modelled jointly with outcomes to improve transport when measurement practice changes \cite{Jeanselme2022DeepJoint}. These studies compare or adapt prediction methods. We instead test an already selected, frozen pipeline, and we define the loss by its structural unit rather than by the categories of missing completely at random (MCAR), missing at random and missing not at random \cite{Rubin1976}.

\subsection{Robustness and calibration under shift}

Corruption benchmarks apply several perturbations at graded severities to fixed models \cite{Hendrycks2019Corruptions}, and WILDS assembles naturally occurring shifts \cite{Koh2021WILDS}. Clinical studies have examined non-stationary features \cite{Nestor2019FeatureRobustness}, temporal shift \cite{Guo2022TemporalShift}, cross-site generalization \cite{Zhang2021ClinicalDG}, worst-case shifts in conditional distributions \cite{Subbaswamy2021Stability} and post-deployment monitoring \cite{Koch2024ShiftSurveillance}. Training-time augmentation and risk extrapolation (REx) aim to improve generalization across environments \cite{Ktena2024MedicalShift,Krueger2021REx}.

Neural-network scores are not necessarily calibrated probabilities \cite{Guo2017Calibration}. Post-hoc mappings such as Platt scaling \cite{Platt1999} may lose their benefit under shift \cite{Ovadia2019Uncertainty}, and reweighting or resampling to correct class imbalance can distort estimated risks \cite{vandenGoorbergh2022ClassImbalance}. Reporting and appraisal guidance recommends assessing calibration alongside discrimination and under conditions that differ from development \cite{Collins2024TRIPODAI,Moons2025PROBASTAI,Lekadir2025FUTUREAI,Vasey2022DECIDEAI}.

The components of our protocol have precedents, and the contribution lies in combining them for frozen clinical time-series pipelines. Table~\ref{tab:related} compares the closest evaluations. The nearest is a MIMIC-IV study that applies test-time degradation along five data-quality dimensions to five mortality classifiers and reports both the area under the receiver operating characteristic curve (AUROC) and the Brier score \cite{IdrisPacha2026DataQuality}. It starts from pre-imputed tabular predictors. We remove recorded entries from an irregular time series and update values, masks and elapsed times together, compare five structural units of loss at measured removal fractions, and evaluate each pipeline through its native probability mapping and through a common calibration step. The common step reduces the influence of differing probability mappings on comparisons of probability quality, although it does not remove differences in architecture or training objective.

\begin{table*}[t]
\centering
\caption{Robustness evaluations most closely related to this study. Severity: how the size of the shift is
varied. Probability quality: how predicted probabilities are assessed under the shift. NLL: negative log-likelihood. ECE$_{10}$: ten-bin expected calibration error.}
\label{tab:related}
\footnotesize
\setlength{\tabcolsep}{5pt}
\begin{tabularx}{\textwidth}{@{}>{\raggedright\arraybackslash}p{112pt}>{\raggedright\arraybackslash}X>{\raggedright\arraybackslash}p{108pt}>{\raggedright\arraybackslash}X@{}}
\toprule
Evaluation & Perturbation or shift & Severity & Probability quality \\
\midrule
Leave-sensors-out tests \cite{Zhang2022RAINDROP,Li2023ViTST} & Whole variables hidden at validation or test time & Share of variables & Not assessed \\
\addlinespace[2pt]
Image corruption benchmark \cite{Hendrycks2019Corruptions} & Common image corruptions & Five levels & Not assessed \\
\addlinespace[2pt]
Uncertainty under shift \cite{Ovadia2019Uncertainty} & Corrupted and out-of-distribution inputs & Graded shift & Calibration and proper scores, including post-hoc calibration \\
\addlinespace[2pt]
Temporal shift in the ICU \cite{Guo2022TemporalShift} & Later admission years (MIMIC-IV) & Observed, not graded & Absolute calibration error \\
\addlinespace[2pt]
Missing-data handling \cite{Digitale2025Missingness} & Simulated missingness in paediatric ICU data & Mechanism and proportion & Not a main outcome (balanced accuracy and mean squared error reported) \\
\addlinespace[2pt]
Clinical data quality \cite{IdrisPacha2026DataQuality} & Five data-quality dimensions in tabular predictors (MIMIC-IV) & Graded corruption & Brier score \\
\midrule
This study & Removal of entries, time blocks, variables, and laboratory or vital-sign groups in ICU time series & Nominal severity and realized removal & NLL and ECE$_{10}$ against a prevalence-only reference, native and common calibration \\
\bottomrule
\end{tabularx}
\end{table*}

\section{Stress-testing protocol}
\label{sec:protocol}

\subsection{Problem formulation}
\label{sec:formulation}

For stay $i$, let
\begin{equation}
X_i \in \mathbb{R}^{T\times F},\qquad M_i \in \{0,1\}^{T\times F},\qquad y_i\in\{0,1\}
\label{eq:patient_record}
\end{equation}
denote the multivariate trajectory over $T$ time bins and $F$ variables, the observation mask ($M_{i,t,f}=1$ if variable $f$ was recorded in bin $t$) and the binary outcome. With feature-wise mean $\mu$ and standard deviation $\sigma$ estimated on the training partition, the values are represented as
\begin{equation}
Z_i = M_i \odot \frac{X_i-\mu}{\sigma},
\label{eq:clean_standardization}
\end{equation}
where $\odot$ is element-wise multiplication. Because observation timing can carry information \cite{Agniel2018Biases}, the representation also contains the time since the last observation of each variable, $\Delta_i = d(M_i)$, computed from the mask with the recurrence of \mbox{GRU-D} \cite{Che2018GRUD} and scaled by $T-1$. The canonical view of the stay is $v_{i,0} = (Z_i, M_i, \Delta_i)$.

A prediction pipeline $m$ maps a view to a probability through an input adapter $\psi_m$, a predictor $f^{(m)}_{\theta_m}$ that returns a logit-scale score, and a probability mapping $c_m$, which is either the logistic sigmoid or a post-hoc calibration map:
\begin{equation}
\tilde{p}^{(m)}_{i,e} = c_m\!\left(f^{(m)}_{\theta_m}\!\left(\psi_m(v_{i,e})\right)\right).
\label{eq:model_probability}
\end{equation}
The object under test is this complete composition, including the selected checkpoint. Pipelines may differ in architecture and input format, but all receive views constructed under the same measurement-loss conditions.

\subsection{Measurement-loss operators}
\label{sec:operators}

A stress environment $e$ is defined by a retention mask $C_{i,e}\in\{0,1\}^{T\times F}$. The stressed view is $v_{i,e} = (Z_{i,e}, M_{i,e}, \Delta_{i,e})$ with
\begin{equation}
M_{i,e} = M_i \odot C_{i,e},\quad
Z_{i,e} = Z_i \odot C_{i,e},\quad
\Delta_{i,e} = d(M_{i,e}).
\label{eq:controlled_view}
\end{equation}
An operator can therefore remove a recorded measurement but cannot create one, and elapsed times always agree with the reduced mask. Stay identity, label and partition are unchanged. Each operator belongs to a family $g$, defined by the structural unit removed, and has a nominal severity $q$:
\begin{itemize}
\item \emph{Entry-wise removal} (MCAR-style): each recorded entry is removed independently with probability $q$.
\item \emph{Time block}: all recorded entries in one contiguous, randomly placed interval of $\max(1,\mathrm{round}(Tq))$ bins are removed.
\item \emph{Feature block}: $\max(1,\mathrm{round}(Fq))$ variables, selected uniformly at random for each stay, are removed for the whole window.
\item \emph{Laboratory dropout} and \emph{vital-sign dropout}: $\mathrm{round}(q|\mathcal{V}|)$ variables of a predefined group $\mathcal{V}$ are removed for the whole window, and $q=1$ removes the group. To mimic an unavailable panel, the subset is shared by each block of 512 consecutive stays.
\end{itemize}

Nominal severity is not a common scale, because block sizes are rounded, variables are observed at different rates and group dropout affects only its own group. The protocol therefore records the realized removal fraction of every scenario,
\begin{equation}
\rho_e = \frac{\sum_i \lVert M_i\rVert_1-\sum_i\lVert M_{i,e}\rVert_1}{\sum_i\lVert M_i\rVert_1},
\label{eq:realized_removal}
\end{equation}
which allows families to be compared at similar amounts of deleted data without assuming that all entries are equally informative. The operators are stylized forms of sporadic gaps, interrupted documentation and unavailable variables or panels. They do not estimate how often such events occur, and they are not a causal model of altered test ordering, which would also change patients' trajectories and outcomes. The most extreme conditions deliberately exceed typical losses.

\subsection{Locking rules}
\label{sec:locking}

Five rules separate development from testing:
\begin{enumerate}[label=(L\arabic*),leftmargin=2.3em]
\item Parameters, normalization statistics and any pre-training or imputation components are estimated on the training partition only.
\item Checkpoints are selected on a development partition. Stressed development data may be used only in environments that are fixed in advance and visible during training.
\item Post-hoc calibrators are fitted once on a separate clean calibration partition and applied unchanged to every test condition.
\item The test scenario bank, including all random masks, is generated from fixed seeds before any test outcome is observed and is shared by all pipelines.
\item No test result is used to retrain, reselect, recalibrate or regenerate anything.
\end{enumerate}
Rule L3 tests how a probability map fitted on clean data behaves under measurement loss. Recalibration on newly collected deployment data is a different question and is not examined.

\subsection{Reliability profile}
\label{sec:profile}

The area under the precision--recall curve (AUPRC), computed as average precision, is the primary discrimination metric because both tasks are imbalanced; AUROC is secondary. Probability quality is measured by the negative log-likelihood (NLL) and the ten-bin expected calibration error (ECE),
\begin{align}
\mathrm{NLL} &= -\frac{1}{N}\sum_{i=1}^{N}\left[y_i\log\tilde{p}_i + (1-y_i)\log(1-\tilde{p}_i)\right],
\label{eq:nll}\\
\mathrm{ECE}_{10} &= \sum_{b=1}^{10}\frac{|B_b|}{N}\left|\operatorname{freq}(B_b)-\operatorname{conf}(B_b)\right|,
\label{eq:ece10}
\end{align}
where $B_b$ is the set of predictions in the $b$-th equal-width bin, $\operatorname{freq}(B_b)$ the observed event rate and $\operatorname{conf}(B_b)$ the mean predicted probability in that bin. NLL is a strictly proper score that reflects both calibration and informativeness. ECE$_{10}$ summarizes calibration only and cannot distinguish useful predictions from nearly constant, well-calibrated ones, so it is read alongside the other metrics. It is never smaller than $|\bar{p}-\bar{y}|$, the absolute difference between the mean predicted probability and the event rate.

A pipeline without individualized information can still look acceptable on some metrics. A constant predictor that returns the event prevalence $\pi$ has AUPRC $\pi$, AUROC 0.5, ECE$_{10}$ close to zero and
\begin{equation}
\mathrm{NLL}_0 = -\left[\pi\log\pi + (1-\pi)\log(1-\pi)\right].
\label{eq:nll0}
\end{equation}
These values serve as diagnostic references: a pipeline with NLL above $\mathrm{NLL}_0$ scores worse on the evaluated sample than the constant predictor.

Let $\Phi_{s,g,q,r}$ denote a metric for replicate $s$, family $g$, severity $q$ and mask realization $r$. The mean-stress value averages over masks, then severities, then families,
\begin{equation}
\Phi^{\mathrm{mean}}_{s} = \frac{1}{G}\sum_{g=1}^{G}\frac{1}{|\mathcal{Q}_g|}\sum_{q\in\mathcal{Q}_g}\frac{1}{|\mathcal{R}_{g,q}|}\sum_{r\in\mathcal{R}_{g,q}}\Phi_{s,g,q,r},
\label{eq:family_balanced_mean}
\end{equation}
where $\mathcal{R}_{g,q}$ is the set of masks, $\mathcal{Q}_g$ the severity grid and $G=5$ the number of families. This family-balanced mean prevents longer severity grids from receiving more weight. Metrics are averaged; predictions are not pooled across masks. The worst-stress AUPRC is the minimum of the mask-averaged values over all families and severities, $A^{\mathrm{worst}}_s=\min_{g,q}A_{s,g,q}$, and the clean-to-worst gap is $A^{\mathrm{clean}}_s - A^{\mathrm{worst}}_s$. Because a pipeline with weak clean discrimination has little to lose, the gap is reported with the absolute values.

\subsection{Statistical inference}
\label{sec:inference}

The unit of replicate-level comparison is a data split with one independently trained instance of each pipeline. Two pipelines $m$ and $m'$ are compared through the paired differences $d_s=\Phi_s(m)-\Phi_s(m')$, their mean $\bar{d}$ and the standardized effect $d_z=\bar{d}/s_d$, where $s_d$ is the standard deviation of the $d_s$. A two-sided sign-flip value gives the proportion of the $2^S$ sign assignments of the $S$ differences whose absolute mean is at least $|\bar{d}|$. With $S=5$, its smallest attainable value is $2/32=0.0625$. Because the splits reuse patients or records, the replicates are not independent samples, and we use $d_z$ and the sign-flip value only to describe the direction and consistency of differences \cite{Nadeau2003Generalization}.

Uncertainty from the finite test sample is quantified with a paired nonparametric bootstrap \cite{Efron1993Bootstrap} over test identifiers (patients for eICU, records for PhysioNet 2019), conditional on the fitted pipelines, calibrators and masks. Within each dataset, the identifiers in any of the $S$ test partitions are pooled and resampled with replacement $B=2{,}000$ times. Each draw gives an identifier one multiplicity wherever it appears, which preserves pairing, and recomputes all metrics and their aggregation, including the worst case. We report 95\% percentile intervals. For the 45 pairwise contrasts of mean-stress AUPRC within a dataset, simultaneous intervals are formed from the distribution of the largest standardized centred contrast; all other intervals are pointwise. The bootstrap does not capture variability from training, model selection or clustering of patients within hospitals.

\section{Experimental setup}
\label{sec:experiments}

\begin{figure*}[p]
\centering
\includegraphics{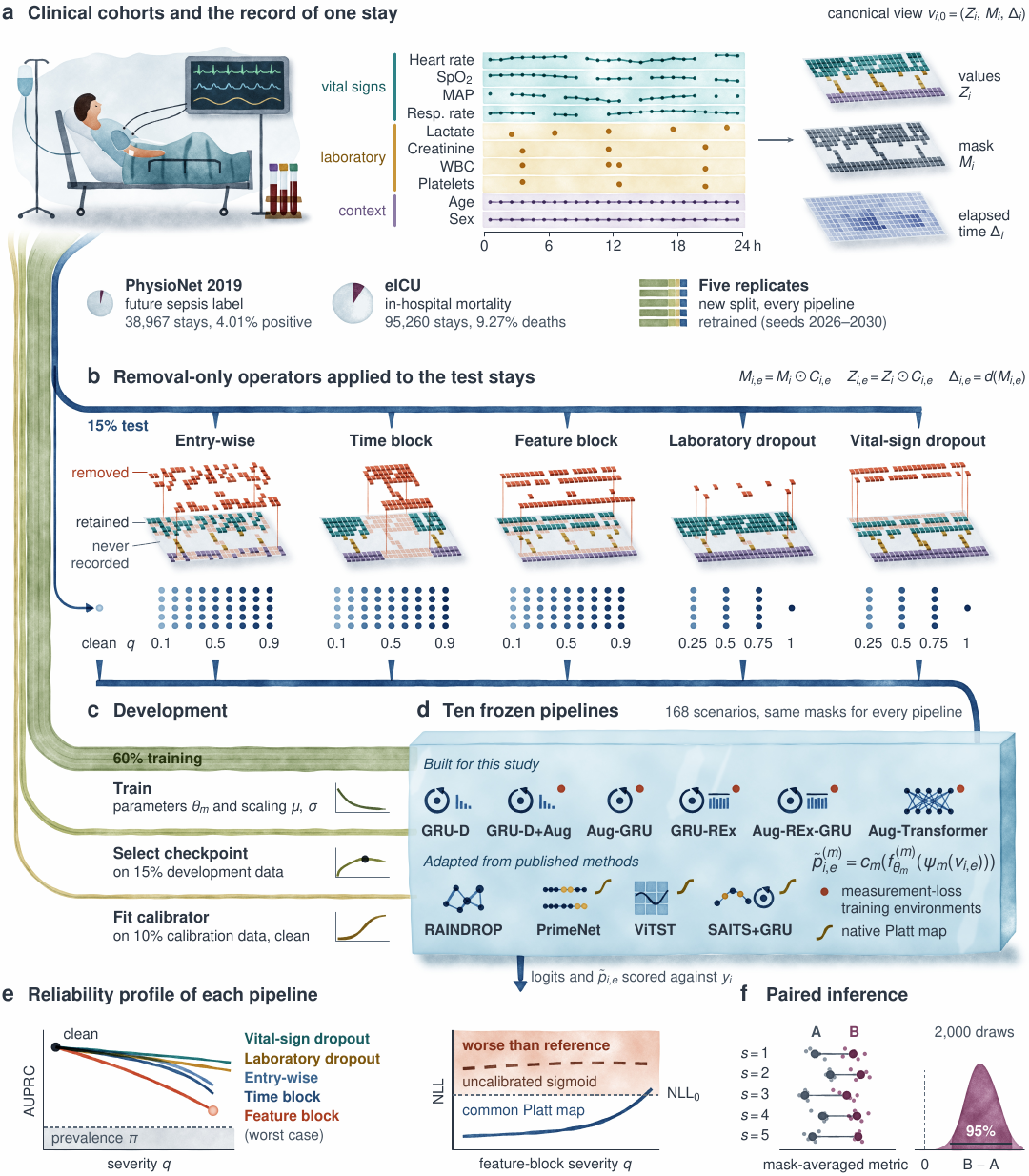}
\caption{Stress-testing protocol for clinical time-series prediction under missing data. \textbf{a}, Each stay is a 24-hour record of vital signs, laboratory and
context variables, given as values $Z_i$, an observation mask $M_i$ and elapsed times $\Delta_i$. Disc area
shows the number of stays and the dark sector the prevalence. \textbf{b}, Five operators remove recorded
entries from the test stays and never add measurements; the clean scenario bypasses them. Each dot is one scenario (severity $q$ by mask), and
strand widths are proportional to partition sizes. \textbf{c}, Training, checkpoint selection and calibration use only non-test partitions. \textbf{d}, The ten frozen pipelines (Table~\ref{tab:pipelines}) are evaluated on the same 168 scenarios per dataset and
replicate. \textbf{e}, AUPRC (from logits) is read against the prevalence $\pi$ and NLL (from probabilities) against the prevalence-only reference $\mathrm{NLL}_0$. \textbf{f}, Two pipelines, A and B, are paired
within each replicate $s$ (small dots, masks), and 2,000 bootstrap draws of test identifiers give a 95\% interval for
B~$-$~A. The record, masks, points and curves are schematic. MAP, mean arterial pressure; SpO$_2$, oxygen saturation; WBC, white blood cells.}
\label{fig:framework}
\end{figure*}

\subsection{Cohorts and partitions}
\label{sec:datasets}

Figure~\ref{fig:framework} summarizes the protocol as applied in this study. We used two public ICU datasets with different endpoints, prevalences and measurement processes. For the PhysioNet/Computing in Cardiology Challenge 2019 data \cite{Reyna2020PhysioNet2019}, the input is the first 24\,h of each stay and the target is a positive Challenge sepsis label at any later time in the record, so the prediction horizon varies between stays; stays whose label became positive within the window were excluded. The cohort has 38,967 stays, 1,563 positive cases (prevalence 4.01\%) and 40 variables. For the eICU Collaborative Research Database \cite{Pollard2018eICU}, measurements from the first 24\,h are used to predict in-hospital mortality. The cohort includes the first unit stay of each patient with known discharge status and an ICU stay of at least 24\,h, and has 95,260 stays, 8,826 deaths (prevalence 9.27\%) and 41 variables. Both datasets use $T=24$ one-hour bins, and 28.59\% (PhysioNet 2019) and 29.84\% (eICU) of the test entries are observed before any stress. The laboratory and vital-sign groups contain 26 and 8 variables on PhysioNet 2019 and 24 and 12 on eICU. The remaining context and static variables belong to neither group but can be removed by the other three operators (Supplementary Table~\ref{tab:S2}). The two tasks are separate applications of the protocol and do not constitute external validation of one model.

Five stratified partitions (seeds 2026--2030) split each cohort into 60\% training, 15\% development, 10\% calibration and 15\% test (PhysioNet 2019: 23,380 / 5,845 / 3,896 / 5,846 stays; eICU: 57,156 / 14,289 / 9,526 / 14,289). Each seed defines one replicate, in which every pipeline is trained independently. No eICU patient appears in more than one partition of a split. PhysioNet 2019 partitions are disjoint at the level of records, because the available identifiers do not allow records of the same person to be linked. Normalization statistics were estimated on each training partition, and stress operators act on the normalized representation.

\subsection{Scenario bank}
\label{sec:scenarios}

The scenario bank contains 168 scenarios per dataset and replicate: one clean reference and 167 stressed scenarios (Table~\ref{tab:scenarios}). Each stochastic condition has five mask realizations (seeds 777--781), whereas removal of a complete variable group is deterministic. Over two datasets, ten pipelines and five replicates this gives 16,800 test evaluations. These are not independent evidence; any comparison rests on five replicates.

\begin{table*}[t]
\centering
\caption{Scenario bank per dataset and replicate. Scenarios are counted as severities $\times$ mask realizations; removal of a complete group ($q=1$) is deterministic and evaluated once. Realized removal: share of recorded test entries removed (Eq.~\ref{eq:realized_removal}) at the lowest and highest severity, averaged over five replicates.}
\label{tab:scenarios}
\footnotesize
\renewcommand{\arraystretch}{1.08}
\setlength{\tabcolsep}{3pt}
\begin{tabular*}{\textwidth}{@{\extracolsep{\fill}}lllrcc@{}}
\toprule
 & & & & \multicolumn{2}{c}{Realized removal} \\
\cmidrule(l){5-6}
Family & Meaning of severity $q$ & Severity grid & Scenarios & PhysioNet 2019 & eICU \\
\midrule
Clean reference & -- & -- & 1 & 0 & 0 \\
Entry-wise (MCAR) & Removal probability of each recorded entry & $0.1,0.2,\dots,0.9$ & $9\times5=45$ & 0.100--0.900 & 0.100--0.900 \\
Time block & Fraction of the 24-h window & $0.1,0.2,\dots,0.9$ & $9\times5=45$ & 0.084--0.930 & 0.083--0.916 \\
Feature block & Fraction of all variables & $0.1,0.2,\dots,0.9$ & $9\times5=45$ & 0.100--0.900 & 0.098--0.903 \\
Laboratory dropout & Fraction of laboratory variables & $0.25,0.5,0.75,1$ & $3\times5+1=16$ & 0.030--0.122 & 0.025--0.098 \\
Vital-sign dropout & Fraction of vital-sign variables & $0.25,0.5,0.75,1$ & $3\times5+1=16$ & 0.111--0.445 & 0.126--0.496 \\
\midrule
Total & & & 168 & & \\
\bottomrule
\end{tabular*}
\end{table*}

\subsection{Prediction pipelines}
\label{sec:pipelines}

Table~\ref{tab:pipelines} lists the ten pipelines. Six were built for this study so that training strategy could be varied within shared architectures. \mbox{GRU-D} \cite{Che2018GRUD} is the missingness-aware recurrent reference, and \GRUDAug{} adds measurement-loss augmentation to the same network. Aug-GRU, GRU-REx and Aug-REx-GRU share a gated recurrent unit (GRU) backbone and use augmentation, risk extrapolation across measurement-loss environments \cite{Krueger2021REx}, or both. Aug-Transformer is an attention-based counterpart trained with augmentation. Four published methods were adapted to the same partitions and stressed views: RAINDROP \cite{Zhang2022RAINDROP}, PrimeNet \cite{Chowdhury2023PrimeNet}, ViTST \cite{Li2023ViTST} and SAITS imputation followed by a GRU classifier (SAITS+GRU) \cite{Du2023SAITS}.

\begin{table*}[t]
\centering
\caption{Design of the ten pipelines. Training environments: measurement-loss conditions seen in training, with their severity; --: condition not used; None: no measurement-loss environment in training. The mixed block is used only in training. GRU-REx and Aug-REx-GRU also include the clean view in their REx environments $\mathcal{E}_{\mathrm{REx}}$. In Aug-REx-GRU, the mixed block is used only for augmentation, and laboratory and vital-sign dropout only for REx. Checkpoint: development data on which AUPRC is maximized (stressed: Eq.~\ref{eq:checkpoint_score}); for SAITS+GRU, the imputer is first selected by mean absolute error (MAE). Map: native probability mapping. $^{\mathrm{a}}$Random masking of individual entries during self-supervised pre-training (PrimeNet) or imputer training (SAITS); not one of the test families (Supplementary Table~\ref{tab:SupplementaryS1}).}
\label{tab:pipelines}
\footnotesize
\renewcommand{\arraystretch}{1.08}
\setlength{\tabcolsep}{3pt}
\begin{tabular*}{\textwidth}{@{\extracolsep{\fill}}lllccccccll@{}}
\toprule
 & & & \multicolumn{6}{c}{Training environments (severity)} & & \\
\cmidrule(lr){4-9}
Pipeline & Model & Training & Entry & Time & Feature & Mixed & Lab. & Vital & Checkpoint & Map \\
\midrule
\multicolumn{11}{@{}l}{\textit{Built for this study}} \\
\mbox{GRU-D} \cite{Che2018GRUD} & GRU-D & Standard & \multicolumn{6}{c}{None (clean views only)} & Clean & Sigmoid \\
GRU-D+Aug & GRU-D & Augmentation & 0.50 & 0.25 & 0.25 & -- & -- & -- & Clean & Sigmoid \\
Aug-GRU & GRU & Augmentation & 0.50 & 0.25 & 0.25 & 0.30 & -- & -- & Clean & Sigmoid \\
GRU-REx & GRU & REx & 0.50 & 0.25 & 0.25 & -- & 0.50 & 0.50 & Clean & Sigmoid \\
Aug-REx-GRU & GRU & Augmentation, REx & 0.50 & 0.25 & 0.25 & 0.30 & 0.50 & 0.50 & Clean, stressed & Sigmoid \\
Aug-Transformer & Transformer & Augmentation & 0.50 & 0.25 & 0.25 & 0.30 & -- & -- & Clean & Sigmoid \\
\addlinespace
\multicolumn{11}{@{}l}{\textit{Adapted from published methods}} \\
RAINDROP \cite{Zhang2022RAINDROP} & Graph-guided network & Standard & \multicolumn{6}{c}{None (clean views only)} & Clean & Sigmoid \\
PrimeNet \cite{Chowdhury2023PrimeNet} & Encoder and classifier & Masked pre-training & \multicolumn{6}{c}{None; entry masking, 5\% per segment$^{\mathrm{a}}$} & Clean & Platt \\
ViTST \cite{Li2023ViTST} & Vision Transformer & Standard & \multicolumn{6}{c}{None (clean views only)} & Clean & Platt \\
SAITS+GRU \cite{Du2023SAITS} & Imputer and GRU & Masked imputation & \multicolumn{6}{c}{None; entry masking, 10\%$^{\mathrm{a}}$} & MAE, then clean & Platt \\
\bottomrule
\end{tabular*}
\end{table*}

Three design features limit interpretation. The training environments cover three or all five of the test families, each at one severity, so exposure-trained pipelines are tested on familiar mechanisms at mostly unseen severities. Native post-hoc calibration is confined to adapted pipelines and is therefore confounded with pipeline origin. Only Aug-REx-GRU is selected on stressed development data. PrimeNet and SAITS+GRU see randomly masked entries during self-supervised pre-training or imputer training, but no adapted pipeline is trained on measurement-loss environments.

\subsection{Training and checkpoint selection}
\label{sec:implementation}

The recurrent study-built pipelines have one layer of width 128, followed by layer normalization, dropout of 0.1 and a linear output. Aug-Transformer projects inputs to width 128, adds a learned positional embedding and applies two pre-normalized encoder layers (four heads, feed-forward width 256, GELU activation, dropout 0.1), mean pooling and the same output head. These six pipelines receive concatenated values, mask and elapsed times and are trained with AdamW (learning rate $10^{-3}$, weight decay $10^{-4}$), gradient-norm clipping at 5.0, batch size 512, at most 70 epochs and an early-stopping patience of 12 epochs. They minimize class-weighted binary cross-entropy,
\begin{equation}
\begin{split}
\ell_{\mathrm{wBCE}}(z,y) &= -\bigl[w_{+}\,y\log\sigma(z) + (1-y)\log\left(1-\sigma(z)\right)\bigr],\\
w_{+}&=N_{\mathrm{neg}}/N_{\mathrm{pos}},
\end{split}
\label{eq:weighted_bce}
\end{equation}
where $z$ is the logit, $\sigma$ here denotes the logistic sigmoid and class counts come from the training partition ($w_{+}\approx 23.9$ for PhysioNet 2019 and $\approx 9.8$ for eICU). \mbox{GRU-D} minimizes the mean loss on clean views, $\mathcal{L}_{\mathrm{clean}}$, and the augmented pipelines minimize the same loss on views whose environment $a$ is sampled from their training set of environments, $\mathcal{L}_{\mathrm{aug}}$. GRU-REx computes the risk $\mathcal{L}_e$ in each environment $e\in\mathcal{E}_{\mathrm{REx}}$ and penalizes the variance of these risks around their mean $\overline{\mathcal{L}}$ \cite{Krueger2021REx},
\begin{equation}
\begin{split}
\mathcal{L}_{\mathrm{REx}} &= \overline{\mathcal{L}} + \lambda_{\mathrm{REx}}V_{\mathrm{env}},\\
V_{\mathrm{env}} &= \frac{1}{|\mathcal{E}_{\mathrm{REx}}|}\sum_{e\in\mathcal{E}_{\mathrm{REx}}}
\left(\mathcal{L}_e-\overline{\mathcal{L}}\right)^2.
\end{split}
\label{eq:rex_loss}
\end{equation}
Aug-REx-GRU combines both strategies with a clean-loss term and a consistency term $\mathcal{L}_{\mathrm{pred}}$, the mean squared difference between $\sigma(z_{i,0})$ and $\sigma(z_{i,a})$:
\begin{equation}
\begin{split}
\mathcal{L}_{\mathrm{Hybrid}} ={}& \tfrac{1}{2}\overline{\mathcal{L}} + \tfrac{1}{2}\mathcal{L}_{\mathrm{aug}}
+ \lambda_{\mathrm{REx}}V_{\mathrm{env}}\\
&+ \lambda_{\mathrm{pred}}\mathcal{L}_{\mathrm{pred}}
+ \lambda_{\mathrm{clean}}\mathcal{L}_{\mathrm{clean}},
\end{split}
\label{eq:hybrid_loss}
\end{equation}
with $\lambda_{\mathrm{REx}}=\lambda_{\mathrm{pred}}=1.0$ and $\lambda_{\mathrm{clean}}=0.25$ throughout.

Five study-built pipelines keep the epoch with the highest clean development AUPRC. Aug-REx-GRU keeps the epoch that maximizes
\begin{equation}
S_{\mathrm{dev}} = \tfrac{1}{2}A^{\mathrm{clean}}_{\mathrm{dev}}
+ \tfrac{1}{2}\,\frac{1}{|\mathcal{E}_{\mathrm{sel}}|}\sum_{e\in\mathcal{E}_{\mathrm{sel}}}A_{\mathrm{dev},e},
\label{eq:checkpoint_score}
\end{equation}
where $A_{\mathrm{dev},e}$ is the development AUPRC in environment $e$ and $\mathcal{E}_{\mathrm{sel}} = \mathcal{E}_{\mathrm{REx}}\setminus\{\mathrm{clean}\}$. Settings of the adapted pipelines, including those that are not documented, are given in Supplementary Table~\ref{tab:SupplementaryS1}. On PhysioNet 2019, all pipelines were trained on the partitions described above. On eICU, training-partition membership was reconstructed from training sources where it had not been recorded directly, and the RAINDROP models were rebuilt from the recorded initialization (Supplementary Section~\ref{sec:provenance}).

\subsection{Probability calibration}
\label{sec:checkpoint}

In their native pathways, PrimeNet, ViTST and SAITS+GRU map logits to probabilities with Platt scaling \cite{Platt1999} constrained to a positive slope, $\tilde{p}=\sigma(az+b)$ with $a>0$, and the other seven pipelines output $\sigma(z)$. To make probability metrics comparable, we also fitted the same form of Platt map to the logits of every pipeline on the clean calibration partition of each replicate and applied it unchanged to all 168 test scenarios. On PhysioNet 2019, this common map is the native map of the three calibrated pipelines; on eICU it coincides with the native map for PrimeNet and SAITS+GRU and differs for ViTST. Temperature scaling ($b=0$), intercept-only recalibration ($a=1$) and the raw sigmoid were evaluated as sensitivity analyses. These maps are monotone and change probabilities but not rankings; AUPRC and AUROC were computed from the logits. The common recalibration and the bootstrap were specified after the primary evaluation design and were not preregistered.

\section{Results}
\label{sec:results}

Point estimates are means $\pm$ sample standard deviations over five replicates. Tables~\ref{tab:main_results} and~\ref{tab:probability} give discrimination and probability quality.

\begin{table*}[p]
\centering
\caption{Discrimination on clean and stressed test data (mean ${\pm}$ SD over five replicates). Higher is better. Mean stress is family-balanced (Eq.~\ref{eq:family_balanced_mean}). 95\% CI: pointwise bootstrap interval for mean-stress AUPRC. Worst stress: mean of the lowest condition within each replicate. Gap: clean minus worst-stress AUPRC. Prevalence-only: constant prediction of the prevalence. $^{\dagger}$Platt map in the native pathway, which does not affect AUPRC or AUROC.}
\label{tab:main_results}
\scriptsize
\renewcommand{\arraystretch}{1.0}
\setlength{\tabcolsep}{2pt}
\begin{tabular*}{\textwidth}{@{\extracolsep{\fill}}lccccccc@{}}
\toprule
 & \multicolumn{5}{c}{AUPRC} & \multicolumn{2}{c}{AUROC} \\
\cmidrule(lr){2-6}\cmidrule(l){7-8}
Pipeline & Clean & Mean stress & 95\% CI & Worst stress & Gap & Clean & Mean stress \\
\midrule
\multicolumn{8}{@{}l}{\textit{PhysioNet 2019}} \\
\mbox{GRU-D} & 0.1577${\pm}$0.0179 & 0.1174${\pm}$0.0047 & [0.1087, 0.1319] & 0.0626${\pm}$0.0016 & 0.0951${\pm}$0.0192 & 0.8124${\pm}$0.0087 & 0.7475${\pm}$0.0092 \\
GRU-D+Aug & 0.1536${\pm}$0.0102 & 0.1271${\pm}$0.0065 & [0.1178, 0.1433] & 0.0680${\pm}$0.0035 & 0.0856${\pm}$0.0097 & 0.8101${\pm}$0.0089 & 0.7659${\pm}$0.0096 \\
Aug-GRU & 0.1489${\pm}$0.0100 & 0.1260${\pm}$0.0079 & [0.1167, 0.1431] & 0.0676${\pm}$0.0025 & 0.0813${\pm}$0.0097 & 0.8106${\pm}$0.0101 & 0.7668${\pm}$0.0062 \\
GRU-REx & 0.1542${\pm}$0.0143 & 0.1286${\pm}$0.0093 & [0.1188, 0.1459] & 0.0705${\pm}$0.0035 & 0.0837${\pm}$0.0129 & 0.8167${\pm}$0.0110 & 0.7701${\pm}$0.0082 \\
Aug-REx-GRU & 0.1553${\pm}$0.0131 & 0.1288${\pm}$0.0086 & [0.1188, 0.1465] & 0.0707${\pm}$0.0034 & 0.0846${\pm}$0.0116 & 0.8100${\pm}$0.0104 & 0.7672${\pm}$0.0071 \\
Aug-Transformer & 0.1616${\pm}$0.0112 & 0.1301${\pm}$0.0078 & [0.1204, 0.1473] & 0.0581${\pm}$0.0104 & 0.1034${\pm}$0.0109 & 0.8163${\pm}$0.0083 & 0.7637${\pm}$0.0075 \\
\addlinespace[2.5pt]
RAINDROP & 0.1070${\pm}$0.0107 & 0.0891${\pm}$0.0048 & [0.0828, 0.1011] & 0.0532${\pm}$0.0020 & 0.0539${\pm}$0.0102 & 0.7650${\pm}$0.0250 & 0.7069${\pm}$0.0121 \\
PrimeNet$^{\dagger}$ & 0.1398${\pm}$0.0112 & 0.1063${\pm}$0.0081 & [0.0989, 0.1202] & 0.0534${\pm}$0.0030 & 0.0864${\pm}$0.0094 & 0.7855${\pm}$0.0176 & 0.7160${\pm}$0.0168 \\
ViTST$^{\dagger}$ & 0.1472${\pm}$0.0218 & 0.1192${\pm}$0.0162 & [0.1104, 0.1353] & 0.0638${\pm}$0.0087 & 0.0834${\pm}$0.0156 & 0.7987${\pm}$0.0160 & 0.7394${\pm}$0.0195 \\
SAITS+GRU$^{\dagger}$ & 0.1225${\pm}$0.0116 & 0.1017${\pm}$0.0086 & [0.0938, 0.1148] & 0.0615${\pm}$0.0046 & 0.0610${\pm}$0.0094 & 0.7731${\pm}$0.0110 & 0.7258${\pm}$0.0130 \\
\addlinespace[2.5pt]
Prevalence-only & 0.0401 & 0.0401 & -- & 0.0401 & -- & 0.5000 & 0.5000 \\
\midrule
\multicolumn{8}{@{}l}{\textit{eICU}} \\
\mbox{GRU-D} & 0.4349${\pm}$0.0209 & 0.3412${\pm}$0.0118 & [0.3302, 0.3539] & 0.1417${\pm}$0.0113 & 0.2932${\pm}$0.0283 & 0.8500${\pm}$0.0077 & 0.7885${\pm}$0.0061 \\
GRU-D+Aug & 0.4458${\pm}$0.0179 & 0.3810${\pm}$0.0136 & [0.3689, 0.3948] & 0.1925${\pm}$0.0088 & 0.2533${\pm}$0.0139 & 0.8534${\pm}$0.0079 & 0.8139${\pm}$0.0072 \\
Aug-GRU & 0.4398${\pm}$0.0189 & 0.3778${\pm}$0.0156 & [0.3656, 0.3914] & 0.1927${\pm}$0.0072 & 0.2471${\pm}$0.0170 & 0.8485${\pm}$0.0088 & 0.8116${\pm}$0.0083 \\
GRU-REx & 0.4387${\pm}$0.0150 & 0.3754${\pm}$0.0142 & [0.3633, 0.3892] & 0.1917${\pm}$0.0076 & 0.2470${\pm}$0.0110 & 0.8487${\pm}$0.0082 & 0.8107${\pm}$0.0089 \\
Aug-REx-GRU & 0.4410${\pm}$0.0144 & 0.3781${\pm}$0.0132 & [0.3659, 0.3915] & 0.1942${\pm}$0.0075 & 0.2467${\pm}$0.0110 & 0.8493${\pm}$0.0077 & 0.8127${\pm}$0.0071 \\
Aug-Transformer & 0.4267${\pm}$0.0156 & 0.3669${\pm}$0.0132 & [0.3548, 0.3803] & 0.1850${\pm}$0.0037 & 0.2417${\pm}$0.0133 & 0.8452${\pm}$0.0062 & 0.8076${\pm}$0.0067 \\
\addlinespace[2.5pt]
RAINDROP & 0.3839${\pm}$0.0249 & 0.3186${\pm}$0.0181 & [0.3073, 0.3322] & 0.1587${\pm}$0.0076 & 0.2252${\pm}$0.0245 & 0.8225${\pm}$0.0124 & 0.7722${\pm}$0.0105 \\
PrimeNet$^{\dagger}$ & 0.4126${\pm}$0.0146 & 0.3408${\pm}$0.0115 & [0.3291, 0.3543] & 0.1503${\pm}$0.0082 & 0.2622${\pm}$0.0068 & 0.8357${\pm}$0.0060 & 0.7866${\pm}$0.0060 \\
ViTST$^{\dagger}$ & 0.4041${\pm}$0.0102 & 0.3336${\pm}$0.0083 & [0.3225, 0.3463] & 0.1525${\pm}$0.0113 & 0.2515${\pm}$0.0159 & 0.8382${\pm}$0.0046 & 0.7895${\pm}$0.0059 \\
SAITS+GRU$^{\dagger}$ & 0.4205${\pm}$0.0164 & 0.3536${\pm}$0.0142 & [0.3414, 0.3679] & 0.1664${\pm}$0.0097 & 0.2541${\pm}$0.0140 & 0.8382${\pm}$0.0068 & 0.7879${\pm}$0.0110 \\
\addlinespace[2.5pt]
Prevalence-only & 0.0927 & 0.0927 & -- & 0.0927 & -- & 0.5000 & 0.5000 \\
\bottomrule
\end{tabular*}
\end{table*}

\begin{table*}[p]
\centering
\caption{Probability quality (mean ${\pm}$ SD over five replicates) in the native pathway of each pipeline and under the common Platt map (Section~\ref{sec:checkpoint}). Lower is better. Prevalence-only: constant prediction of the prevalence, with NLL equal to $\mathrm{NLL}_0$; a higher NLL is worse than this reference. $^{\dagger}$Native pathway with a Platt map, identical to the common map on PhysioNet 2019; all other native pathways are uncalibrated sigmoid outputs.}
\label{tab:probability}
\scriptsize
\renewcommand{\arraystretch}{1.0}
\setlength{\tabcolsep}{2pt}
\begin{tabular*}{\textwidth}{@{\extracolsep{\fill}}lcccccccc@{}}
\toprule
 & \multicolumn{4}{c}{NLL} & \multicolumn{4}{c}{ECE$_{10}$} \\
\cmidrule(lr){2-5}\cmidrule(l){6-9}
 & \multicolumn{2}{c}{Clean} & \multicolumn{2}{c}{Mean stress} & \multicolumn{2}{c}{Clean} & \multicolumn{2}{c}{Mean stress} \\
\cmidrule(lr){2-3}\cmidrule(lr){4-5}\cmidrule(lr){6-7}\cmidrule(l){8-9}
Pipeline & Native & Common & Native & Common & Native & Common & Native & Common \\
\midrule
\multicolumn{9}{@{}l}{\textit{PhysioNet 2019}} \\
\mbox{GRU-D} & 0.4963${\pm}$0.0776 & 0.1422${\pm}$0.0007 & 0.3856${\pm}$0.0630 & 0.1643${\pm}$0.0020 & 0.2726${\pm}$0.0444 & 0.0027${\pm}$0.0019 & 0.1924${\pm}$0.0418 & 0.0152${\pm}$0.0011 \\
GRU-D+Aug & 0.4628${\pm}$0.0598 & 0.1429${\pm}$0.0014 & 0.3786${\pm}$0.0379 & 0.1589${\pm}$0.0032 & 0.2562${\pm}$0.0451 & 0.0035${\pm}$0.0020 & 0.1963${\pm}$0.0348 & 0.0125${\pm}$0.0014 \\
Aug-GRU & 0.5721${\pm}$0.0763 & 0.1429${\pm}$0.0019 & 0.4291${\pm}$0.0564 & 0.1642${\pm}$0.0035 & 0.3326${\pm}$0.0492 & 0.0030${\pm}$0.0021 & 0.2385${\pm}$0.0391 & 0.0152${\pm}$0.0017 \\
GRU-REx & 0.4600${\pm}$0.0141 & 0.1414${\pm}$0.0023 & 0.3857${\pm}$0.0125 & 0.1569${\pm}$0.0018 & 0.2716${\pm}$0.0113 & 0.0032${\pm}$0.0017 & 0.2177${\pm}$0.0096 & 0.0121${\pm}$0.0013 \\
Aug-REx-GRU & 0.4913${\pm}$0.1030 & 0.1424${\pm}$0.0017 & 0.4209${\pm}$0.0863 & 0.1558${\pm}$0.0022 & 0.2815${\pm}$0.0681 & 0.0036${\pm}$0.0018 & 0.2346${\pm}$0.0604 & 0.0111${\pm}$0.0013 \\
Aug-Transformer & 0.6155${\pm}$0.0907 & 0.1411${\pm}$0.0017 & 0.4653${\pm}$0.0756 & 0.1675${\pm}$0.0049 & 0.3629${\pm}$0.0512 & 0.0019${\pm}$0.0012 & 0.2619${\pm}$0.0499 & 0.0151${\pm}$0.0013 \\
\addlinespace[2.5pt]
RAINDROP & 0.5532${\pm}$0.0746 & 0.1502${\pm}$0.0036 & 0.3355${\pm}$0.0423 & 0.2002${\pm}$0.0131 & 0.3429${\pm}$0.0426 & 0.0030${\pm}$0.0011 & 0.1757${\pm}$0.0364 & 0.0233${\pm}$0.0019 \\
PrimeNet$^{\dagger}$ & 0.1470${\pm}$0.0029 & 0.1470${\pm}$0.0029 & 0.1654${\pm}$0.0043 & 0.1654${\pm}$0.0043 & 0.0023${\pm}$0.0015 & 0.0023${\pm}$0.0015 & 0.0117${\pm}$0.0027 & 0.0117${\pm}$0.0027 \\
ViTST$^{\dagger}$ & 0.1449${\pm}$0.0047 & 0.1449${\pm}$0.0047 & 0.1566${\pm}$0.0025 & 0.1566${\pm}$0.0025 & 0.0047${\pm}$0.0023 & 0.0047${\pm}$0.0023 & 0.0124${\pm}$0.0008 & 0.0124${\pm}$0.0008 \\
SAITS+GRU$^{\dagger}$ & 0.1495${\pm}$0.0022 & 0.1495${\pm}$0.0022 & 0.1665${\pm}$0.0069 & 0.1665${\pm}$0.0069 & 0.0028${\pm}$0.0014 & 0.0028${\pm}$0.0014 & 0.0153${\pm}$0.0019 & 0.0153${\pm}$0.0019 \\
\addlinespace[2.5pt]
Prevalence-only & 0.1683 & 0.1683 & 0.1683 & 0.1683 & $\approx0$ & $\approx0$ & $\approx0$ & $\approx0$ \\
\midrule
\multicolumn{9}{@{}l}{\textit{eICU}} \\
\mbox{GRU-D} & 0.4628${\pm}$0.0389 & 0.2297${\pm}$0.0044 & 0.5621${\pm}$0.0575 & 0.2642${\pm}$0.0058 & 0.2308${\pm}$0.0288 & 0.0052${\pm}$0.0014 & 0.2715${\pm}$0.0298 & 0.0264${\pm}$0.0085 \\
GRU-D+Aug & 0.4907${\pm}$0.0438 & 0.2274${\pm}$0.0043 & 0.4897${\pm}$0.0333 & 0.2481${\pm}$0.0046 & 0.2526${\pm}$0.0240 & 0.0056${\pm}$0.0008 & 0.2500${\pm}$0.0217 & 0.0128${\pm}$0.0029 \\
Aug-GRU & 0.4995${\pm}$0.0279 & 0.2299${\pm}$0.0050 & 0.4858${\pm}$0.0207 & 0.2494${\pm}$0.0037 & 0.2556${\pm}$0.0217 & 0.0060${\pm}$0.0013 & 0.2475${\pm}$0.0210 & 0.0144${\pm}$0.0023 \\
GRU-REx & 0.4357${\pm}$0.0595 & 0.2299${\pm}$0.0041 & 0.4337${\pm}$0.0630 & 0.2492${\pm}$0.0037 & 0.2119${\pm}$0.0398 & 0.0052${\pm}$0.0019 & 0.2087${\pm}$0.0493 & 0.0130${\pm}$0.0012 \\
Aug-REx-GRU & 0.4585${\pm}$0.0503 & 0.2295${\pm}$0.0040 & 0.4508${\pm}$0.0551 & 0.2492${\pm}$0.0032 & 0.2301${\pm}$0.0353 & 0.0050${\pm}$0.0010 & 0.2213${\pm}$0.0416 & 0.0139${\pm}$0.0029 \\
Aug-Transformer & 0.4711${\pm}$0.0161 & 0.2323${\pm}$0.0034 & 0.4554${\pm}$0.0319 & 0.2514${\pm}$0.0044 & 0.2402${\pm}$0.0146 & 0.0059${\pm}$0.0014 & 0.2321${\pm}$0.0267 & 0.0153${\pm}$0.0034 \\
\addlinespace[2.5pt]
RAINDROP & 0.4962${\pm}$0.0170 & 0.2431${\pm}$0.0060 & 0.4041${\pm}$0.0143 & 0.2776${\pm}$0.0047 & 0.2611${\pm}$0.0120 & 0.0055${\pm}$0.0010 & 0.1837${\pm}$0.0126 & 0.0326${\pm}$0.0023 \\
PrimeNet$^{\dagger}$ & 0.2367${\pm}$0.0029 & 0.2367${\pm}$0.0029 & 0.2610${\pm}$0.0033 & 0.2610${\pm}$0.0033 & 0.0050${\pm}$0.0010 & 0.0050${\pm}$0.0010 & 0.0178${\pm}$0.0026 & 0.0178${\pm}$0.0026 \\
ViTST$^{\dagger}$ & 0.2626${\pm}$0.0174 & 0.2369${\pm}$0.0027 & 0.2802${\pm}$0.0200 & 0.2611${\pm}$0.0027 & 0.0406${\pm}$0.0109 & 0.0057${\pm}$0.0040 & 0.0383${\pm}$0.0144 & 0.0191${\pm}$0.0038 \\
SAITS+GRU$^{\dagger}$ & 0.2350${\pm}$0.0036 & 0.2350${\pm}$0.0036 & 0.2584${\pm}$0.0048 & 0.2584${\pm}$0.0048 & 0.0053${\pm}$0.0010 & 0.0053${\pm}$0.0011 & 0.0172${\pm}$0.0038 & 0.0172${\pm}$0.0038 \\
\addlinespace[2.5pt]
Prevalence-only & 0.3086 & 0.3086 & 0.3086 & 0.3086 & $\approx0$ & $\approx0$ & $\approx0$ & $\approx0$ \\
\bottomrule
\end{tabular*}
\end{table*}

\subsection{Mechanism and amount of measurement loss (RQ1)}
\label{sec:res_rq1}

\begin{figure*}[t]
\centering
\includegraphics[width=\textwidth]{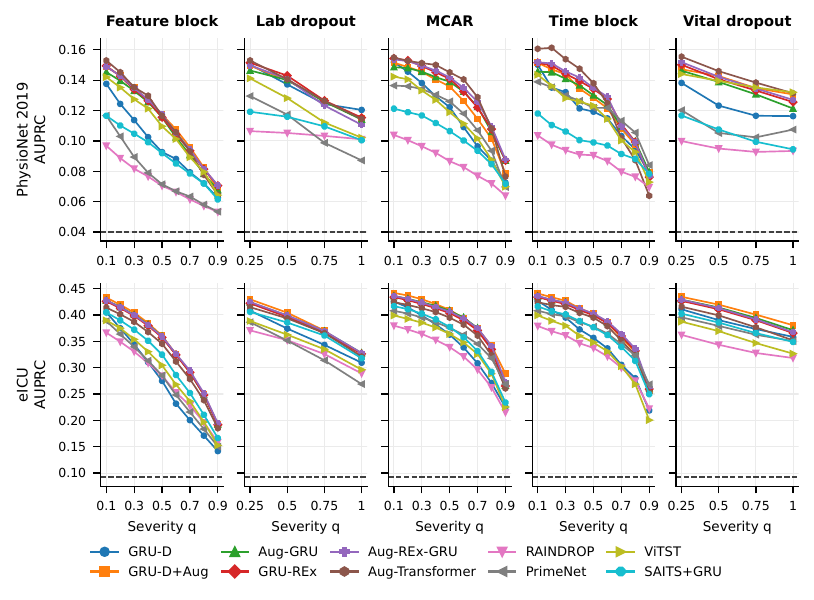}
\caption{Discrimination under increasing measurement loss: AUPRC severity-response profiles for the five loss families on PhysioNet 2019
(top) and eICU (bottom). The panel labels MCAR, Lab dropout and Vital dropout denote entry-wise removal, laboratory dropout and vital-sign dropout. Each point is the mean over five replicates of the mask-averaged AUPRC.
Laboratory and vital-sign dropout at $q=1$ remove the whole group and are deterministic. The
dashed line is the prevalence (0.0401 for PhysioNet 2019 and 0.0927 for eICU), which is the AUPRC of an uninformative predictor.}
\label{fig:severity_auprc}
\end{figure*}

\begin{figure*}[t]
\centering
\includegraphics[width=\textwidth]{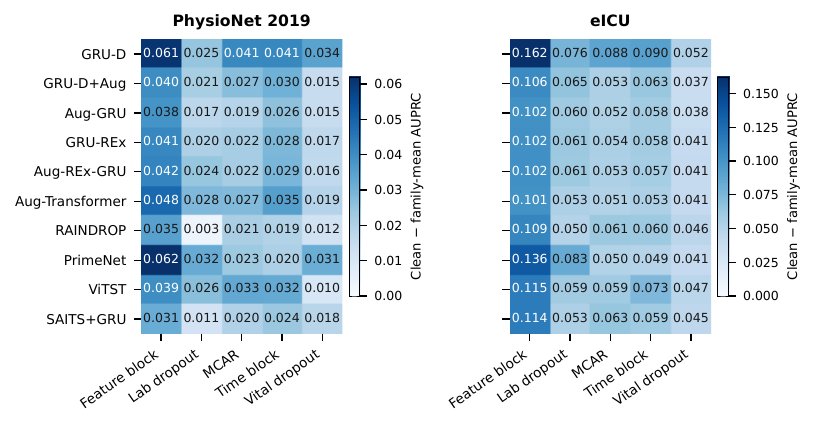}
\caption{Loss of discrimination by type of missing measurement: clean AUPRC minus family-mean AUPRC for each pipeline and measurement-loss family, averaged
over five replicates. Family labels are as in Fig.~\ref{fig:severity_auprc}, and each dataset has its own colour scale. Larger values mean a larger loss
relative to the pipeline's own clean performance; absolute AUPRC is given in
Table~\ref{tab:main_results}.}
\label{fig:family_heatmap}
\end{figure*}

Removing whole variables caused the largest losses of discrimination. Feature-block removal produced the largest family-mean AUPRC loss for all ten pipelines on both datasets (Figs.~\ref{fig:severity_auprc} and~\ref{fig:family_heatmap}), and feature block at $q=0.9$ had the lowest replicate-mean AUPRC in 19 of the 20 pipeline--dataset combinations. The exception was Aug-Transformer on PhysioNet 2019, for which time block at $q=0.9$ was marginally lower ($0.0638$ against $0.0644$). Vital-sign dropout was the least damaging family in 16 of the 20 combinations, including all ten on eICU. For most pipelines, entry-wise and time-block curves were comparatively flat up to about $q=0.6$ and then fell more steeply, whereas feature-block curves fell from the lowest severity onward.

The difference between these mechanisms did not arise from different amounts of data removed. Entry-wise and feature-block removal deleted almost the same share of recorded entries at every severity, with mean realized fractions that differed by at most 0.0006 on PhysioNet 2019 and 0.012 on eICU (Supplementary Table~\ref{tab:S3} and Fig.~\ref{fig:realized}). Nevertheless, feature-block AUPRC was lower than entry-wise AUPRC at all nine severities for all 20 combinations. At $q=0.9$ the difference was 0.006--0.019 on PhysioNet 2019 and 0.056--0.118 on eICU.

Group dropout showed the same dissociation. Removing the whole laboratory group deleted 12.2\% (PhysioNet 2019) and 9.8\% (eICU) of the recorded entries, about as much as entry-wise removal at $q=0.1$, but reduced AUPRC more than that condition for every pipeline. For \GRUDAug{}, AUPRC was $0.1146$ against $0.1515$ on PhysioNet 2019 and $0.3203$ against $0.4417$ on eICU. Removing all vital signs deleted 44.5\% and 49.6\% of the recorded entries, yet laboratory dropout caused the larger family-mean loss in 17 of the 20 combinations; the exceptions were \mbox{GRU-D}, RAINDROP and SAITS+GRU on PhysioNet 2019. This contrast applies to the groups as defined, which differ in size, and says nothing about individual variables.

Every pipeline stayed above the prevalence, the AUPRC of an uninformative predictor, even under its worst condition: worst-stress AUPRC was 1.33--1.76 times the prevalence on PhysioNet 2019 and 1.53--2.10 times on eICU (bootstrap intervals in Supplementary Table~\ref{tab:S4}). AUROC showed a similar pattern, with feature-block removal giving the largest family-mean loss in all 20 combinations and vital-sign dropout the smallest in 15 (Supplementary Fig.~\ref{fig:auroc}).

\subsection{Training-time exposure to measurement loss (RQ2)}
\label{sec:res_rq2}

\mbox{GRU-D} and \GRUDAug{} differ only in training-time augmentation and form the most controlled contrast in the study. Their clean AUPRC was similar, with differences smaller than one between-replicate standard deviation. Under stress, augmentation increased mean-stress AUPRC by $0.0097$ on PhysioNet 2019 ($0.1174\to0.1271$; simultaneous bootstrap interval $0.0015$ to $0.0179$; $d_z=1.72$) and by $0.0398$ on eICU ($0.3412\to0.3810$; $0.0341$ to $0.0455$; $d_z=4.57$). The increase was present in all five replicates on both datasets (sign-flip value 0.0625). Worst-stress AUPRC increased by $0.0054$ and $0.0508$, and the feature-block loss fell from 39\% to 26\% of clean AUPRC on PhysioNet 2019 and from 37\% to 24\% on eICU. Losses under laboratory and vital-sign dropout were also smaller, although neither family was in the augmentation sampler; because feature-block augmentation also removes members of both groups, this is not evidence of transfer to unseen mechanisms.

The stress test did not separate the four recurrent exposure-trained pipelines (\GRUDAug{}, Aug-GRU, GRU-REx and Aug-REx-GRU). Their mean-stress AUPRC spanned 0.1260--0.1288 on PhysioNet 2019 and 0.3754--0.3810 on eICU, ranges smaller than the between-replicate standard deviations, and none of the twelve simultaneous intervals between them excluded zero, although three pointwise intervals on eICU did (Supplementary Table~\ref{tab:S5}). Aug-Transformer could not be distinguished from this group on PhysioNet 2019 but had lower mean-stress AUPRC on eICU, by 0.0086--0.0142, with all four simultaneous intervals excluding zero. The REx-based pipelines had the highest observed worst-stress AUPRC, but the margins were within replicate variation, and Aug-REx-GRU also uses a different checkpoint rule.

The five exposure-trained pipelines had higher mean-stress AUPRC than the four adapted pipelines. All 40 pairwise $d_z$ values were positive (Supplementary Fig.~\ref{fig:effect}); with five replicates their magnitudes are imprecise, so we rely on their signs and on the bootstrap intervals. Of the 40 simultaneous intervals, 35 excluded zero; the exceptions were the contrasts with ViTST on PhysioNet 2019. \mbox{GRU-D}, which was built for this study but trained without exposure, did not share this advantage: its intervals excluded zero in its favour only against RAINDROP on both datasets and SAITS+GRU on PhysioNet 2019, and it was lower than SAITS+GRU on eICU. The separation is thus consistent with a role of exposure rather than of pipeline origin alone, but it remains descriptive because architecture, training procedure and tuning also differ. Clean performance was informative about performance under stress without determining it. The rank correlation between clean and mean-stress AUPRC was 0.82 on PhysioNet 2019 and 0.96 on eICU ($n=10$), yet \mbox{GRU-D} ranked second on clean AUPRC and seventh on mean-stress AUPRC on PhysioNet 2019.

\subsection{Discrimination and probability reliability (RQ3)}
\label{sec:res_rq3}

\begin{figure*}[t]
\centering
\includegraphics[width=0.84\textwidth]{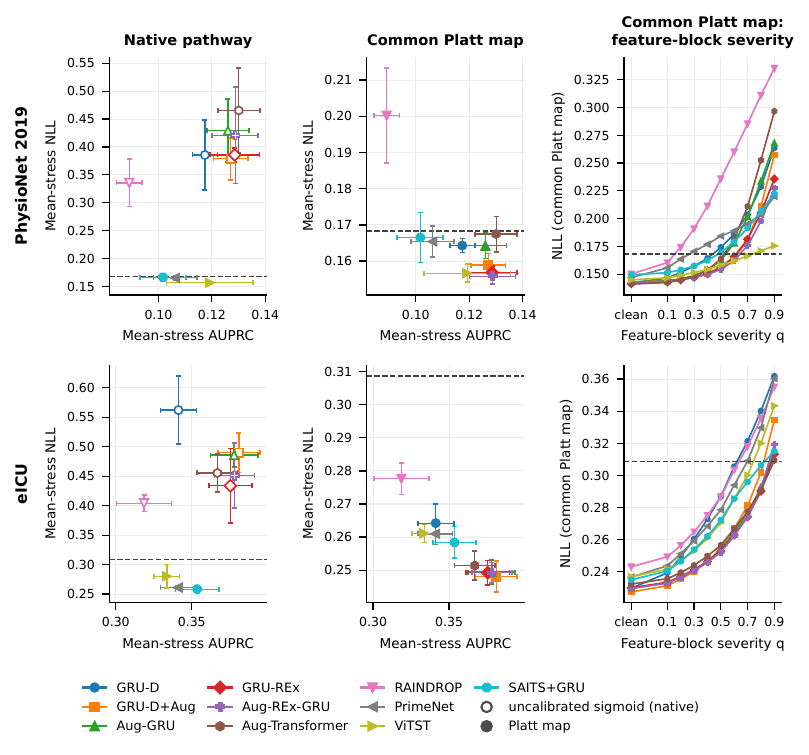}
\caption{Discrimination and probability quality under measurement loss on PhysioNet 2019 (top) and eICU (bottom).
Left and middle: mean-stress AUPRC against mean-stress NLL in each pipeline's native pathway and
under the common Platt map; error bars are between-replicate standard deviations, open markers
denote uncalibrated sigmoid outputs and filled markers Platt maps. Right: NLL under the common
Platt map as a function of feature-block severity, starting from the clean test set. The dashed
line is $\mathrm{NLL}_0$, the NLL of a constant prediction equal to the prevalence
(Eq.~\ref{eq:nll0}; 0.168 for PhysioNet 2019 and 0.309 for eICU); points above it score worse than
that constant prediction. Vertical scales differ between panels.}
\label{fig:robustness_calibration}
\end{figure*}

The native pathways differ by design: study-built pipelines use class-weighted loss and raw sigmoid outputs, and only three adapted pipelines apply a Platt map. In these pathways, pipelines with better discrimination under stress did not have better probability quality under stress (Fig.~\ref{fig:robustness_calibration}, left). The seven pipelines with uncalibrated sigmoid outputs had mean-stress NLL above the prevalence-only reference on both tasks (PhysioNet 2019: 0.3355--0.4653 against 0.1683; eICU: 0.4041--0.5621 against 0.3086), whereas the three Platt-calibrated pipelines were below it (0.1566--0.1665 and 0.2584--0.2802; Table~\ref{tab:probability}). Higher mean-stress AUPRC was accompanied by higher, that is worse, native NLL (Spearman correlation 0.72 on PhysioNet 2019 and 0.53 on eICU; $n=10$).

Class weighting is a plausible explanation for much of this miscalibration. Without a calibration map, all ten pipelines scored worse than $\mathrm{NLL}_0$ even on the clean test set (Supplementary Table~\ref{tab:S6}). At the population optimum of Eq.~\eqref{eq:weighted_bce}, weighting positive cases by $w_+$ shifts the logit by $\log w_+$, which maps $p=\pi$ to 0.5 when $w_+=(1-\pi)/\pi$ \cite{vandenGoorbergh2022ClassImbalance}. Fitted models need not reach that optimum, but the recalibration results agree with this account. Intercept-only recalibration recovered a median of 100\% of the clean NLL improvement achieved by the full Platt map (range 81--100\%), whereas temperature scaling recovered a median of 3\% (0--34\%). The fitted offsets of the study-built pipelines averaged $-3.01$ to $-3.39$ on PhysioNet 2019 and $-2.13$ to $-2.39$ on eICU, close to the predicted $-\log w_+$ of $-3.18$ and $-2.28$ (Supplementary Table~\ref{tab:S7}). RAINDROP, for which class weighting is undocumented, had similar offsets, whereas ViTST departed most from this pattern.

Under the common Platt map, this grouping was no longer present (Fig.~\ref{fig:robustness_calibration}, middle). It reduced clean and mean-stress NLL and ECE$_{10}$ for every pipeline on both datasets, and all 40 pointwise intervals for the change in mean-stress NLL and ECE$_{10}$ relative to the raw sigmoid excluded zero, without adjustment for multiplicity (Supplementary Table~\ref{tab:S8}). Mean-stress NLL fell below $\mathrm{NLL}_0$ for all ten pipelines on eICU and for nine on PhysioNet 2019, where RAINDROP remained above it (0.2002). With the pathway held fixed, better discrimination went with better probability quality, strongly on eICU and weakly on PhysioNet 2019 (rank correlation between mean-stress AUPRC and NLL $-0.95$ and $-0.49$).

Probability quality under the clean-fitted map nevertheless deteriorated under stress (Fig.~\ref{fig:robustness_calibration}, right; Supplementary Figs.~\ref{fig:nll_platt} and~\ref{fig:ece_platt}). Under the common map, NLL and ECE$_{10}$ were higher at the highest than at the lowest severity in every family for every pipeline. ECE$_{10}$ was 0.0019--0.0060 on clean data and reached 0.039 (PhysioNet 2019) and 0.084 (eICU) at $q=0.9$. At feature block $q=0.9$, replicate-mean NLL exceeded $\mathrm{NLL}_0$ for all ten pipelines on both datasets (PhysioNet 2019: 0.176--0.335 against 0.168; eICU: 0.309--0.362 against 0.309), although AUPRC was still 1.3--2.1 times the prevalence. The smallest excess, for Aug-Transformer on eICU (0.3094 against 0.3086), was marginal, with three of five replicates below the reference. Across the 35 stress conditions, NLL exceeded $\mathrm{NLL}_0$ in 6 to 24 conditions per pipeline on PhysioNet 2019 and in 1 to 8 on eICU. A pipeline can thus retain ranking above chance yet score worse than a prevalence-only predictor, although this comparison lacks intervals and does not show that the calibrator alone caused the deterioration.

Native calibration error could also be misleading. For the seven uncalibrated pipelines on PhysioNet 2019, ECE$_{10}$ fell under feature-block removal from 0.25--0.35 at $q=0.1$ to 0.019--0.038 at $q=0.9$, while AUPRC fell to 40--50\% of its clean value (Supplementary Figs.~\ref{fig:nll_native} and~\ref{fig:ece_native}). Because ECE$_{10}$ bounds $|\bar{p}-\bar{y}|$ from above, the mean predicted risk had moved to within about 0.04 of the 4\% event rate. The lower ECE$_{10}$ is thus consistent with predictions drifting toward a low event rate and is not evidence of better risk prediction. On eICU, the exposure-trained pipelines and RAINDROP moved in the same direction but less strongly, whereas ECE$_{10}$ of \mbox{GRU-D} rose from 0.24 to 0.34. This decline was absent under the common map.

\subsection{Agreement between summary criteria (RQ4)}
\label{sec:res_rq4}

The four summaries did not yield a single ranking. The worst case was determined largely by one condition: in 17 of the 20 combinations, every replicate reached its minimum under feature block at $q=0.9$. Worst-case results therefore depend on the tested severity grid. The clean-to-worst gap favoured the weakest pipeline: RAINDROP had the smallest gap on both datasets together with the lowest clean and mean-stress AUPRC. Conversely, Aug-Transformer had the highest clean and mean-stress AUPRC on PhysioNet 2019 but also the largest gap, and its worst-stress AUPRC ($0.0581$) was below that of \mbox{GRU-D} ($0.0626$) because time-block removal at $q=0.9$ reduced its performance sharply in some replicates.

The leading pipeline also changed with the criterion. Clean and mean-stress AUPRC were highest for Aug-Transformer on PhysioNet 2019 and \GRUDAug{} on eICU, but neither led in every family. Worst-stress AUPRC was highest for Aug-REx-GRU on both datasets. Native mean-stress NLL was lowest for ViTST on PhysioNet 2019 and SAITS+GRU on eICU, and NLL under the common map was lowest for Aug-REx-GRU and \GRUDAug{}, respectively. The simultaneous intervals did not show either discrimination leader to be better than all alternatives. Family weighting mattered little: omitting any one family or tripling its weight (computed from Fig.~\ref{fig:family_heatmap}) left both leaders unchanged, kept every exposure-trained pipeline above every adapted one and gave rank correlations of at least 0.98 with the equal-weight ranking.

\section{Discussion}
\label{sec:discussion}

\subsection{Principal findings}

In both tasks, the structural unit of loss mattered beyond the fraction of entries removed. At closely matched removal fractions, losing whole variables was more damaging than losing scattered entries at every severity for all 20 pipeline--dataset combinations. One possible explanation, which we did not test separately, is that sporadic or contiguous gaps leave some observations of most variables, whereas whole-variable loss eliminates entire trajectories. These results do not conflict with a paediatric comparison in which the amount of missingness mattered more than the classical mechanism \cite{Digitale2025Missingness}, because our operators vary the structural unit removed rather than the classical mechanism. A single missingness rate may therefore be an incomplete description of a robustness test.

Training with simulated measurement loss improved discrimination under stress in the one architecture tested with and without it (\mbox{GRU-D}), in agreement with evidence that augmentation can improve robustness under shift \cite{Ktena2024MedicalShift}. Augmentation, risk extrapolation and their combination performed similarly, and the available comparisons do not identify an optimal strategy. The advantage of exposure-trained over adapted pipelines cannot be attributed causally to exposure, and small differences among these systems should not drive deployment choices.

Discrimination under stress did not guarantee reliable probabilities. Native log loss grouped pipelines by post-hoc calibration, which was confounded with pipeline origin, rather than by AUPRC, consistent with the effect of class weighting on estimated risks \cite{vandenGoorbergh2022ClassImbalance}. A common Platt map removed most of this difference, but under severe whole-variable loss all ten pipelines had replicate-mean log loss above the prevalence-only reference while still ranking patients better than chance. This resembles the erosion of calibration under other shifts \cite{Ovadia2019Uncertainty}; loss of predictive information and changed score distributions, not only the frozen calibrator, may contribute. Discrimination and probability quality should therefore be evaluated jointly and for each condition.

\subsection{Recommendations for robustness evaluation}
\label{sec:reuse}

A measurement-loss stress test is a screening and diagnostic procedure for a specified pipeline and intended use. It does not certify clinical safety. Informed by these results, we suggest five practices:
\begin{enumerate}
\item Define plausible losses of entries, time windows, variables and measurement groups before testing, and report severity-response profiles with both nominal severity and the realized fraction removed.
\item Report clean, mean-stress and per-condition discrimination, the worst case with the condition that produced it, and the clean-to-worst gap alongside absolute values, because model rankings can change with the summary used.
\item Assess the probabilities that the pipeline delivers, with the deployed probability mapping kept fixed. NLL and a calibration summary should be read alongside AUPRC and against a prevalence-only reference; neither a low ECE$_{10}$ nor a good AUPRC alone establishes reliable risks.
\item Set failure criteria and follow-up actions for the intended use, independently of the stress-test outcomes; NLL above the prevalence-only reference, for example, warrants investigation.
\item Separate sources of uncertainty. Average repeated masks within each retraining, pair comparisons on identical splits and scenarios, and report variability between retrainings separately from bootstrap intervals.
\end{enumerate}
The protocol can be applied to any frozen pipeline that returns a score from values, an observation mask and elapsed times, provided that variable groups can be defined and a clean calibration partition is available. These practices could complement established guidance on the reporting and appraisal of prediction models \cite{Collins2024TRIPODAI,Moons2025PROBASTAI}; they do not replace external or prospective evaluation \cite{Lekadir2025FUTUREAI,Vasey2022DECIDEAI}.

\subsection{Limitations and future work}
\label{sec:limitations}

All perturbations were synthetic and were imposed on fixed retrospective observations and outcomes. They measure sensitivity to removing recorded information, not the consequences of changes in test ordering, patient management or observation policies \cite{Agniel2018Biases}. Mixtures of failures, loss that depends on patient state and actual site-level changes were not evaluated. Laboratory and vital-sign subsets were shared across blocks of 512 consecutive stays, so their composition depends on the order of stays. The family-balanced mean weights families equally regardless of how often failures occur in practice, although rankings were insensitive to reweighting single families (Section~\ref{sec:res_rq4}), and feature-block removal at $q=0.9$ is a deliberately severe condition.

The study covers two retrospective US ICU tasks, and agreement between them is not external validation. The results do not apply to eICU stays shorter than 24 hours. The five replicates share many patients, and the bootstrap intervals are conditional on the fitted pipelines. The comparisons of NLL with the prevalence-only reference are based on replicate means without intervals. ECE$_{10}$ uses equal-width bins, which can hide miscalibration among the few high-risk predictions when the outcome is rare. The evaluation does not address patient subgroups, decision thresholds, alert consequences or clinical utility.

The ten pipelines do not represent all approaches. The study targets deep sequence pipelines that consume the masked time series directly, and no regression or tree-based model was included. Only the \mbox{GRU-D} comparison isolates a single change. Other comparisons combine architecture, objective, tuning and checkpoint policy, and the adapted pipelines were evaluated without matched hyperparameter searches. Published results are not directly comparable; for example, the published RAINDROP result on PhysioNet 2019 used a different sepsis target \cite{Zhang2022RAINDROP}, so the lower performance of our adaptation is not evidence of a general disadvantage. Some eICU training settings are not documented, and training-partition membership for nine eICU pipelines was reconstructed, at least in part, from training sources, which limits verification of individual runs. Every main finding was also observed on PhysioNet 2019, where all training partitions were recorded directly, so no conclusion rests on eICU alone. The numerical results also depend on data preprocessing and stored outputs that cannot be reproduced from the paper and supplement alone.

The most immediate extension is to test whether synthetic profiles predict performance when recording practices actually differ, for example across hospitals in eICU. Further work could test calibration that accounts for measurement availability, matched training interventions and links between reliability profiles and decision curves.

\section{Conclusion}
\label{sec:conclusion}

We applied a protocol for stress testing frozen clinical time-series prediction pipelines under missing data to ten pipelines on two ICU tasks. For every pipeline on both tasks, losing whole variables was more damaging than losing a similar share of individual entries, and measurement-loss augmentation improved the stressed discrimination of a fixed \mbox{GRU-D} architecture. Under a Platt map fitted on clean data, replicate-mean NLL at 90\% feature-block removal exceeded the prevalence-only reference for all ten pipelines on both tasks, in one case marginally, while AUPRC remained above the prevalence. We therefore recommend that robustness evaluations report severity profiles by loss mechanism, the realized fraction removed, worst-case conditions and probability metrics against a reference. Hospital-aware and prospective validation is needed before such profiles can inform deployment decisions.

\backhead{Author contributions}

Md Saiful Arefin: Conceptualization, Methodology, Software, Validation, Formal analysis, Investigation, Data curation, Project administration, Supervision. S M Asiful Islam Saky: Methodology, Software, Validation, Formal analysis, Investigation, Visualization, Writing -- original draft, Writing -- review \& editing. Mohammad Saiful Islam: Visualization, Writing -- original draft, Writing -- review \& editing.

\backhead{Data availability}

The PhysioNet/Computing in Cardiology Challenge 2019 data (version 1.0.0) are openly available under the Creative Commons Attribution 4.0 International licence \cite{PhysioNetChallenge2019} at \url{https://doi.org/10.13026/v64v-d857}. The eICU Collaborative Research Database (version 2.0) is available to credentialed PhysioNet users who complete the required training and sign the data use agreement \cite{PhysioNeteICU2019} at \url{https://doi.org/10.13026/C2WM1R}. No new patient data were collected.

\backhead{Code availability}

The analysis and scenario-generation code and the aggregated benchmark outputs will be released in a public repository upon acceptance.

\backhead{Ethics statement}

This study is a secondary analysis of de-identified data. The PhysioNet 2019 Challenge data were collected with institutional review board approval and de-identified before release \cite{Reyna2020PhysioNet2019}. The eICU database was de-identified under the Safe Harbor provision of the Health Insurance Portability and Accountability Act, and access was obtained through PhysioNet credentialing \cite{Pollard2018eICU}. We did not attempt to re-identify any individual, and no new consent was required.

\backhead{Use of generative AI}

During the preparation of this work, the authors used ChatGPT to improve the clarity and language of the text. The authors then reviewed and edited the content as needed and take full responsibility for the content of the publication.

\makeatletter
\let\tcbibitem\bibitem
\def\bibitem{\ifnum\value{NAT@ctr}=43 \balance\interlinepenalty=10000 \fi\tcbibitem}
\makeatother
\bibliographystyle{unsrtnat}
\bibliography{references}

@article{Xie2022TemporalEHR,
  author  = {Xie, Feng and Yuan, Han and Ning, Yilin and Ong, Marcus Eng Hock and Feng, Mengling and Hsu, Wynne and Chakraborty, Bibhas and Liu, Nan},
  title   = {Deep learning for temporal data representation in electronic health records: A systematic review of challenges and methodologies},
  journal = {Journal of Biomedical Informatics},
  volume  = {126},
  pages   = {103980},
  year    = {2022},
  doi     = {10.1016/j.jbi.2021.103980}
}

@article{Sun2026IrregularMedicalTS,
  author  = {Sun, Chenxi and Song, Moxian and Cai, Derun and Zhang, Baofeng and Li, Hongyan and Hong, Shenda},
  title   = {A review of deep learning methods for irregularly sampled medical time series data},
  journal = {Health Data Science},
  volume  = {6},
  pages   = {0456},
  year    = {2026},
  doi     = {10.34133/hds.0456}
}

@article{Che2018GRUD,
  author  = {Che, Zhengping and Purushotham, Sanjay and Cho, Kyunghyun and Sontag, David and Liu, Yan},
  title   = {Recurrent neural networks for multivariate time series with missing values},
  journal = {Scientific Reports},
  volume  = {8},
  pages   = {6085},
  year    = {2018},
  doi     = {10.1038/s41598-018-24271-9}
}

@article{Du2023SAITS,
  author  = {Du, Wenjie and C{\^o}t{\'e}, David and Liu, Yan},
  title   = {{SAITS}: Self-attention-based imputation for time series},
  journal = {Expert Systems with Applications},
  volume  = {219},
  pages   = {119619},
  year    = {2023},
  doi     = {10.1016/j.eswa.2023.119619}
}

@inproceedings{Chowdhury2023PrimeNet,
  author    = {Chowdhury, Ranak Roy and Li, Jiacheng and Zhang, Xiyuan and Hong, Dezhi and Gupta, Rajesh K. and Shang, Jingbo},
  title     = {{PrimeNet}: Pre-training for irregular multivariate time series},
  booktitle = {Proceedings of the AAAI Conference on Artificial Intelligence},
  volume    = {37},
  pages     = {7184--7192},
  year      = {2023},
  doi       = {10.1609/aaai.v37i6.25876}
}

@inproceedings{Zhang2022RAINDROP,
  author    = {Zhang, Xiang and Zeman, Marko and Tsiligkaridis, Theodoros and Zitnik, Marinka},
  title     = {Graph-guided network for irregularly sampled multivariate time series},
  booktitle = {International Conference on Learning Representations},
  year      = {2022}
}

@inproceedings{Li2023ViTST,
  author    = {Li, Zekun and Li, Shiyang and Yan, Xifeng},
  title     = {Time series as images: Vision transformer for irregularly sampled time series},
  booktitle = {Advances in Neural Information Processing Systems},
  volume    = {36},
  pages     = {49187--49204},
  year      = {2023},
  doi       = {10.52202/075280-2139}
}

@inproceedings{Wei2023CoFormer,
  author    = {Wei, Yuxi and Peng, Juntong and He, Tong and Xu, Chenxin and Zhang, Jian and Pan, Shirui and Chen, Siheng},
  title     = {Compatible transformer for irregularly sampled multivariate time series},
  booktitle = {2023 IEEE International Conference on Data Mining (ICDM)},
  pages     = {1409--1414},
  year      = {2023},
  doi       = {10.1109/ICDM58522.2023.00183}
}

@inproceedings{Yalavarthi2024GraFITi,
  author    = {Yalavarthi, Vijaya Krishna and Madhusudhanan, Kiran and Scholz, Randolf and Ahmed, Nourhan and Burchert, Johannes and Jawed, Shayan and Born, Stefan and Schmidt-Thieme, Lars},
  title     = {{GraFITi}: Graphs for forecasting irregularly sampled time series},
  booktitle = {Proceedings of the AAAI Conference on Artificial Intelligence},
  volume    = {38},
  pages     = {16255--16263},
  year      = {2024},
  doi       = {10.1609/aaai.v38i15.29560}
}

@inproceedings{Zhang2023Warpformer,
  author    = {Zhang, Jiawen and Zheng, Shun and Cao, Wei and Bian, Jiang and Li, Jia},
  title     = {Warpformer: A multi-scale modeling approach for irregular clinical time series},
  booktitle = {Proceedings of the 29th ACM SIGKDD Conference on Knowledge Discovery and Data Mining},
  pages     = {3273--3285},
  year      = {2023},
  doi       = {10.1145/3580305.3599543}
}

@article{Rubin1976,
  author  = {Rubin, Donald B.},
  title   = {Inference and missing data},
  journal = {Biometrika},
  volume  = {63},
  number  = {3},
  pages   = {581--592},
  year    = {1976},
  doi     = {10.1093/biomet/63.3.581}
}

@article{Liu2023MissingValuesReview,
  author  = {Liu, Mingxuan and Li, Siqi and Yuan, Han and Ong, Marcus Eng Hock and Ning, Yilin and Xie, Feng and Saffari, Seyed Ehsan and Shang, Yuqing and Volovici, Victor and Chakraborty, Bibhas and Liu, Nan},
  title   = {Handling missing values in healthcare data: A systematic review of deep learning-based imputation techniques},
  journal = {Artificial Intelligence in Medicine},
  volume  = {142},
  pages   = {102587},
  year    = {2023},
  doi     = {10.1016/j.artmed.2023.102587}
}

@article{Ren2024MissingEHR,
  author  = {Ren, Wenhui and Liu, Zheng and Wu, Yanqiu and Zhang, Zhilong and Hong, Shenda and Liu, Huixin and others},
  title   = {Moving beyond medical statistics: A systematic review on missing data handling in electronic health records},
  journal = {Health Data Science},
  volume  = {4},
  pages   = {0176},
  year    = {2024},
  doi     = {10.34133/hds.0176}
}

@article{Ferri2023ExtremeMissing,
  author  = {Ferri, Pablo and Romero-Garcia, Nekane and Badenes, Rafael and Lora-Pablos, David and Morales, Teresa Garc{\'i}a and G{\'o}mez de la C{\'a}mara, Agust{\'i}n and Garc{\'i}a-G{\'o}mez, Juan M. and S{\'a}ez, Carlos},
  title   = {Extremely missing numerical data in Electronic Health Records for machine learning can be managed through simple imputation methods considering informative missingness: A comparative of solutions in a {COVID-19} mortality case study},
  journal = {Computer Methods and Programs in Biomedicine},
  volume  = {242},
  pages   = {107803},
  year    = {2023},
  doi     = {10.1016/j.cmpb.2023.107803}
}

@article{Agniel2018Biases,
  author  = {Agniel, Denis and Kohane, Isaac S. and Weber, Griffin M.},
  title   = {Biases in electronic health record data due to processes within the healthcare system: retrospective observational study},
  journal = {BMJ},
  volume  = {361},
  pages   = {k1479},
  year    = {2018},
  doi     = {10.1136/bmj.k1479}
}

@article{Sperrin2020MissingPrediction,
  author  = {Sperrin, Matthew and Martin, Glen P. and Sisk, Rose and Peek, Niels},
  title   = {Missing data should be handled differently for prediction than for description or causal explanation},
  journal = {Journal of Clinical Epidemiology},
  volume  = {125},
  pages   = {183--187},
  year    = {2020},
  doi     = {10.1016/j.jclinepi.2020.03.028}
}

@article{Getzen2023MissingnessEquity,
  author  = {Getzen, Emily and Ungar, Lyle and Mowery, Danielle and Jiang, Xiaoqian and Long, Qi},
  title   = {Mining for equitable health: Assessing the impact of missing data in electronic health records},
  journal = {Journal of Biomedical Informatics},
  volume  = {139},
  pages   = {104269},
  year    = {2023},
  doi     = {10.1016/j.jbi.2022.104269}
}

@article{Tan2025StructuredMissingness,
  author  = {Tan, Jianbin and Zhang, Yan and Hong, Chuan and Cai, T. Tony and Cai, Tianxi and Zhang, Anru R.},
  title   = {Integrated analysis for electronic health records with structured and sporadic missingness},
  journal = {Journal of Biomedical Informatics},
  volume  = {171},
  pages   = {104933},
  year    = {2025},
  doi     = {10.1016/j.jbi.2025.104933}
}

@article{Lin2025MissingnessPrediction,
  author  = {Lin, Shanshan and Groenwold, Rolf H. H. and Mehta, Hemalkumar B. and Kim, Ji Soo and Segal, Jodi B.},
  title   = {Addressing missingness in predictive models that use electronic health record data},
  journal = {Annals of Internal Medicine},
  volume  = {178},
  number  = {10},
  pages   = {1451--1463},
  year    = {2025},
  doi     = {10.7326/ANNALS-24-01516}
}

@article{Digitale2025Missingness,
  author  = {Digitale, Jean and Franzon, Deborah and Pletcher, Mark J. and McCulloch, Charles E. and Gennatas, Efstathios D.},
  title   = {Methods for addressing missingness in electronic health record data for clinical prediction models: Comparative evaluation},
  journal = {JMIR Medical Informatics},
  volume  = {13},
  pages   = {e79307},
  year    = {2025},
  doi     = {10.2196/79307}
}

@misc{Jeanselme2022DeepJoint,
  author       = {Jeanselme, Vincent and Martin, Glen and Peek, Niels and Sperrin, Matthew and Tom, Brian and Barrett, Jessica},
  title        = {{DeepJoint}: Robust survival modelling under clinical presence shift},
  howpublished = {arXiv preprint arXiv:2205.13481},
  year         = {2022},
  doi          = {10.48550/arXiv.2205.13481},
  note         = {\doi{10.48550/arXiv.2205.13481}}
}

@inproceedings{Hendrycks2019Corruptions,
  author    = {Hendrycks, Dan and Dietterich, Thomas},
  title     = {Benchmarking neural network robustness to common corruptions and perturbations},
  booktitle = {International Conference on Learning Representations},
  year      = {2019}
}

@inproceedings{Koh2021WILDS,
  author    = {Koh, Pang Wei and Sagawa, Shiori and Marklund, Henrik and Xie, Sang Michael and Zhang, Marvin and Balsubramani, Akshay and Hu, Weihua and Yasunaga, Michihiro and Phillips, Richard Lanas and Gao, Irena and Lee, Tony and David, Etienne and Stavness, Ian and Guo, Wei and Earnshaw, Berton and Haque, Imran and Beery, Sara M. and Leskovec, Jure and Kundaje, Anshul and Pierson, Emma and Levine, Sergey and Finn, Chelsea and Liang, Percy},
  title     = {{WILDS}: A benchmark of in-the-wild distribution shifts},
  booktitle = {Proceedings of the 38th International Conference on Machine Learning},
  series    = {Proceedings of Machine Learning Research},
  volume    = {139},
  pages     = {5637--5664},
  year      = {2021}
}

@inproceedings{Subbaswamy2021Stability,
  author    = {Subbaswamy, Adarsh and Adams, Roy and Saria, Suchi},
  title     = {Evaluating model robustness and stability to dataset shift},
  booktitle = {Proceedings of the 24th International Conference on Artificial Intelligence and Statistics},
  series    = {Proceedings of Machine Learning Research},
  volume    = {130},
  pages     = {2611--2619},
  year      = {2021}
}

@inproceedings{Nestor2019FeatureRobustness,
  author    = {Nestor, Bret and McDermott, Matthew B. A. and Boag, Willie and Berner, Gabriela and Naumann, Tristan and Hughes, Michael C. and Goldenberg, Anna and Ghassemi, Marzyeh},
  title     = {Feature robustness in non-stationary health records: Caveats to deployable model performance in common clinical machine learning tasks},
  booktitle = {Proceedings of the 4th Machine Learning for Healthcare Conference},
  series    = {Proceedings of Machine Learning Research},
  volume    = {106},
  pages     = {381--405},
  year      = {2019}
}

@inproceedings{Zhang2021ClinicalDG,
  author    = {Zhang, Haoran and Dullerud, Natalie and Seyyed-Kalantari, Laleh and Morris, Quaid and Joshi, Shalmali and Ghassemi, Marzyeh},
  title     = {An empirical framework for domain generalization in clinical settings},
  booktitle = {Proceedings of the Conference on Health, Inference, and Learning},
  pages     = {279--290},
  year      = {2021},
  doi       = {10.1145/3450439.3451878}
}

@article{Finlayson2021DatasetShift,
  author  = {Finlayson, Samuel G. and Subbaswamy, Adarsh and Singh, Karandeep and Bowers, John and Kupke, Annabel and Zittrain, Jonathan and Kohane, Isaac S. and Saria, Suchi},
  title   = {The clinician and dataset shift in artificial intelligence},
  journal = {New England Journal of Medicine},
  volume  = {385},
  number  = {3},
  pages   = {283--286},
  year    = {2021},
  doi     = {10.1056/NEJMc2104626}
}

@article{Koch2024ShiftSurveillance,
  author  = {Koch, Lisa M. and Baumgartner, Christian F. and Berens, Philipp},
  title   = {Distribution shift detection for the postmarket surveillance of medical {AI} algorithms: a retrospective simulation study},
  journal = {npj Digital Medicine},
  volume  = {7},
  pages   = {120},
  year    = {2024},
  doi     = {10.1038/s41746-024-01085-w}
}

@article{Ktena2024MedicalShift,
  author  = {Ktena, Ira and Wiles, Olivia and Albuquerque, Isabela and Rebuffi, Sylvestre-Alvise and Tanno, Ryutaro and Roy, Abhijit Guha and Azizi, Shekoofeh and Belgrave, Danielle and Kohli, Pushmeet and Cemgil, Taylan and Karthikesalingam, Alan and Gowal, Sven},
  title   = {Generative models improve fairness of medical classifiers under distribution shifts},
  journal = {Nature Medicine},
  volume  = {30},
  number  = {4},
  pages   = {1166--1173},
  year    = {2024},
  doi     = {10.1038/s41591-024-02838-6}
}

@inproceedings{Krueger2021REx,
  author    = {Krueger, David and Caballero, Ethan and Jacobsen, Joern-Henrik and Zhang, Amy and Binas, Jonathan and Zhang, Dinghuai and Le Priol, Remi and Courville, Aaron},
  title     = {Out-of-distribution generalization via risk extrapolation ({REx})},
  booktitle = {Proceedings of the 38th International Conference on Machine Learning},
  series    = {Proceedings of Machine Learning Research},
  volume    = {139},
  pages     = {5815--5826},
  year      = {2021}
}

@inproceedings{Guo2017Calibration,
  author    = {Guo, Chuan and Pleiss, Geoff and Sun, Yu and Weinberger, Kilian Q.},
  title     = {On calibration of modern neural networks},
  booktitle = {Proceedings of the 34th International Conference on Machine Learning},
  series    = {Proceedings of Machine Learning Research},
  volume    = {70},
  pages     = {1321--1330},
  year      = {2017}
}

@inproceedings{Ovadia2019Uncertainty,
  author    = {Ovadia, Yaniv and Fertig, Emily and Ren, Jie and Nado, Zachary and Sculley, D. and Nowozin, Sebastian and Dillon, Joshua and Lakshminarayanan, Balaji and Snoek, Jasper},
  title     = {Can you trust your model's uncertainty? {E}valuating predictive uncertainty under dataset shift},
  booktitle = {Advances in Neural Information Processing Systems},
  volume    = {32},
  year      = {2019}
}

@article{SilvaFilho2023Calibration,
  author  = {Silva Filho, Telmo and Song, Hao and Perello-Nieto, Miquel and Santos-Rodriguez, Raul and Kull, Meelis and Flach, Peter},
  title   = {Classifier calibration: a survey on how to assess and improve predicted class probabilities},
  journal = {Machine Learning},
  volume  = {112},
  number  = {9},
  pages   = {3211--3260},
  year    = {2023},
  doi     = {10.1007/s10994-023-06336-7}
}

@article{VanCalster2019Calibration,
  author  = {Van Calster, Ben and McLernon, David J. and van Smeden, Maarten and Wynants, Laure and Steyerberg, Ewout W.},
  title   = {Calibration: the {A}chilles heel of predictive analytics},
  journal = {BMC Medicine},
  volume  = {17},
  pages   = {230},
  year    = {2019},
  doi     = {10.1186/s12916-019-1466-7}
}

@article{vandenGoorbergh2022ClassImbalance,
  author  = {van den Goorbergh, Ruben and van Smeden, Maarten and Timmerman, Dirk and Van Calster, Ben},
  title   = {The harm of class imbalance corrections for risk prediction models: illustration and simulation using logistic regression},
  journal = {Journal of the American Medical Informatics Association},
  volume  = {29},
  number  = {9},
  pages   = {1525--1534},
  year    = {2022},
  doi     = {10.1093/jamia/ocac093}
}

@incollection{Platt1999,
  author    = {Platt, John C.},
  title     = {Probabilistic outputs for support vector machines and comparisons to regularized likelihood methods},
  booktitle = {Advances in Large Margin Classifiers},
  editor    = {Smola, Alexander J. and Bartlett, Peter and Sch{\"o}lkopf, Bernhard and Schuurmans, Dale},
  publisher = {MIT Press},
  address   = {Cambridge, MA},
  pages     = {61--74},
  year      = {1999}
}

@article{Nadeau2003Generalization,
  author  = {Nadeau, Claude and Bengio, Yoshua},
  title   = {Inference for the generalization error},
  journal = {Machine Learning},
  volume  = {52},
  number  = {3},
  pages   = {239--281},
  year    = {2003},
  doi     = {10.1023/A:1024068626366}
}

@article{Wiens2019DoNoHarm,
  author  = {Wiens, Jenna and Saria, Suchi and Sendak, Mark and Ghassemi, Marzyeh and Liu, Vincent X. and Doshi-Velez, Finale and Jung, Kenneth and Heller, Katherine and Kale, David and Saeed, Mohammed and Ossorio, Pilar N. and Thadaney-Israni, Sonoo and Goldenberg, Anna},
  title   = {Do no harm: a roadmap for responsible machine learning for health care},
  journal = {Nature Medicine},
  volume  = {25},
  number  = {9},
  pages   = {1337--1340},
  year    = {2019},
  doi     = {10.1038/s41591-019-0548-6}
}

@article{Collins2024TRIPODAI,
  author  = {Collins, Gary S. and Moons, Karel G. M. and Dhiman, Paula and Riley, Richard D. and Beam, Andrew L. and Van Calster, Ben and Ghassemi, Marzyeh and Liu, Xiaoxuan and Reitsma, Johannes B. and van Smeden, Maarten and others},
  title   = {{TRIPOD+AI} statement: updated guidance for reporting clinical prediction models that use regression or machine learning methods},
  journal = {BMJ},
  volume  = {385},
  pages   = {e078378},
  year    = {2024},
  doi     = {10.1136/bmj-2023-078378}
}

@article{Vasey2022DECIDEAI,
  author  = {Vasey, Baptiste and Nagendran, Myura and Campbell, Bruce and Clifton, David A. and Collins, Gary S. and Denaxas, Spiros and Denniston, Alastair K. and Faes, Livia and Geerts, Bart and Ibrahim, Mudathir and others},
  title   = {Reporting guideline for the early-stage clinical evaluation of decision support systems driven by artificial intelligence: {DECIDE-AI}},
  journal = {Nature Medicine},
  volume  = {28},
  number  = {5},
  pages   = {924--933},
  year    = {2022},
  doi     = {10.1038/s41591-022-01772-9}
}

@article{Lekadir2025FUTUREAI,
  author  = {Lekadir, Karim and Frangi, Alejandro F. and Porras, Antonio R. and Glocker, Ben and Cintas, Celia and Langlotz, Curtis P. and Weicken, Eva and Asselbergs, Folkert W. and Prior, Fred and Collins, Gary S. and others},
  title   = {{FUTURE-AI}: international consensus guideline for trustworthy and deployable artificial intelligence in healthcare},
  journal = {BMJ},
  volume  = {388},
  pages   = {e081554},
  year    = {2025},
  doi     = {10.1136/bmj-2024-081554}
}

@article{Moons2025PROBASTAI,
  author  = {Moons, Karel G. M. and Damen, Johanna A. A. and Kaul, Tabea and Hooft, Lotty and Andaur Navarro, Constanza and Dhiman, Paula and Beam, Andrew L. and Van Calster, Ben and Celi, Leo Anthony and Denaxas, Spiros and others},
  title   = {{PROBAST+AI}: an updated quality, risk of bias, and applicability assessment tool for prediction models using regression or artificial intelligence methods},
  journal = {BMJ},
  volume  = {388},
  pages   = {e082505},
  year    = {2025},
  doi     = {10.1136/bmj-2024-082505}
}

@article{Reyna2020PhysioNet2019,
  author  = {Reyna, Matthew A. and Josef, Christopher S. and Jeter, Russell and Shashikumar, Supreeth P. and Westover, M. Brandon and Nemati, Shamim and Clifford, Gari D. and Sharma, Ashish},
  title   = {Early prediction of sepsis from clinical data: The {PhysioNet/Computing} in {Cardiology} {Challenge} 2019},
  journal = {Critical Care Medicine},
  volume  = {48},
  number  = {2},
  pages   = {210--217},
  year    = {2020},
  doi     = {10.1097/CCM.0000000000004145}
}

@misc{PhysioNetChallenge2019,
  author       = {Reyna, Matthew and Josef, Chris and Jeter, Russell and Shashikumar, Supreeth and Moody, Benjamin and Westover, M. Brandon and Sharma, Ashish and Nemati, Shamim and Clifford, Gari D.},
  title        = {Early prediction of sepsis from clinical data: The {PhysioNet/Computing} in {Cardiology} {Challenge} 2019 (version 1.0.0)},
  howpublished = {PhysioNet},
  year         = {2019},
  doi          = {10.13026/v64v-d857},
  note         = {\doi{10.13026/v64v-d857}}
}

@article{Pollard2018eICU,
  author  = {Pollard, Tom J. and Johnson, Alistair E. W. and Raffa, Jesse D. and Celi, Leo A. and Mark, Roger G. and Badawi, Omar},
  title   = {The {eICU} {Collaborative} {Research} {Database}, a freely available multi-center database for critical care research},
  journal = {Scientific Data},
  volume  = {5},
  pages   = {180178},
  year    = {2018},
  doi     = {10.1038/sdata.2018.178}
}

@misc{PhysioNeteICU2019,
  author       = {Pollard, Tom and Johnson, Alistair and Raffa, Jesse and Celi, Leo Anthony and Badawi, Omar and Mark, Roger},
  title        = {{eICU} {Collaborative} {Research} {Database} (version 2.0)},
  howpublished = {PhysioNet},
  year         = {2019},
  doi          = {10.13026/C2WM1R},
  note         = {\doi{10.13026/C2WM1R}}
}

@book{Efron1993Bootstrap,
  author    = {Efron, Bradley and Tibshirani, Robert J.},
  title     = {An Introduction to the Bootstrap},
  publisher = {Chapman \& Hall/CRC},
  address   = {New York},
  year      = {1993},
  doi       = {10.1201/9780429246593}
}

@article{IdrisPacha2026DataQuality,
  author  = {Idris Pacha, Nour and Aloui, Saber and
             Rabaoui, Asma and Escudie, Antony and
             Riou, J{\'e}r{\'e}mie},
  title   = {Test-Time Data Quality Degradation in
             Clinical {ML}: A Systematic Robustness
             Analysis on {MIMIC-IV}},
  journal = {Studies in Health Technology and Informatics},
  volume  = {336},
  pages   = {203--207},
  year    = {2026},
  doi     = {10.3233/SHTI260137}
}

@inproceedings{Zhou2023MissingnessShift,
  author    = {Zhou, Helen and Balakrishnan, Sivaraman and Lipton, Zachary C.},
  title     = {Domain adaptation under missingness shift},
  booktitle = {Proceedings of the 26th International Conference on Artificial Intelligence and Statistics},
  series    = {Proceedings of Machine Learning Research},
  volume    = {206},
  pages     = {9577--9606},
  year      = {2023}
}

@misc{Rockenschaub2024MissingnessShift,
  author       = {Rockenschaub, Patrick and Xian, Zhicong and Zamanian, Alireza and Piperno, Marta and Ciora, Octavia-Andreea and Pachl, Elisabeth and Ahmidi, Narges},
  title        = {Robust prediction under missingness shifts},
  howpublished = {arXiv preprint arXiv:2406.16484},
  year         = {2024},
  doi          = {10.48550/arXiv.2406.16484},
  note         = {\doi{10.48550/arXiv.2406.16484}}
}

@article{Sisk2023MissingIndicators,
  author  = {Sisk, Rose and Sperrin, Matthew and Peek, Niels and van Smeden, Maarten and Martin, Glen Philip},
  title   = {Imputation and missing indicators for handling missing data in the development and deployment of clinical prediction models: A simulation study},
  journal = {Statistical Methods in Medical Research},
  volume  = {32},
  number  = {8},
  pages   = {1461--1477},
  year    = {2023},
  doi     = {10.1177/09622802231165001}
}

@article{Guo2022TemporalShift,
  author  = {Guo, Lin Lawrence and Pfohl, Stephen R. and Fries, Jason and Johnson, Alistair E. W. and Posada, Jose and Aftandilian, Catherine and Shah, Nigam and Sung, Lillian},
  title   = {Evaluation of domain generalization and adaptation on improving model robustness to temporal dataset shift in clinical medicine},
  journal = {Scientific Reports},
  volume  = {12},
  pages   = {2726},
  year    = {2022},
  doi     = {10.1038/s41598-022-06484-1}
}

@article{Mitra2023StructuredMissingness,
  author  = {Mitra, Robin and McGough, Sarah F. and Chakraborti, Tapabrata and Holmes, Chris and Copping, Ryan and Hagenbuch, Niels and Biedermann, Stefanie and Noonan, Jack and Lehmann, Brieuc and Shenvi, Aditi and others},
  title   = {Learning from data with structured missingness},
  journal = {Nature Machine Intelligence},
  volume  = {5},
  number  = {1},
  pages   = {13--23},
  year    = {2023},
  doi     = {10.1038/s42256-022-00596-z}
}

\clearpage
\nobalance
\setcounter{section}{0}
\setcounter{table}{0}
\setcounter{figure}{0}
\renewcommand{\tablename}{Supplementary Table}
\renewcommand{\figurename}{Supplementary Figure}
\renewcommand{\thetable}{S\arabic{table}}
\renewcommand{\thefigure}{S\arabic{figure}}
\renewcommand{\thesection}{S\arabic{section}}
\renewcommand{\theHtable}{supp.\arabic{table}}
\renewcommand{\theHfigure}{supp.\arabic{figure}}
\renewcommand{\theHsection}{supp.\arabic{section}}

\supphead{Stress testing clinical time-series prediction models under missing data:\\ retained discrimination does not ensure reliable risk probabilities}

\noindent Values are means over five split-and-training replicates (seeds 2026--2030), after averaging the five masks of each stochastic condition (seeds 777--781), and values in parentheses are standard deviations. Intervals in square brackets are 95\% bootstrap intervals over test identifiers (PhysioNet 2019 records; eICU patients; $B=2{,}000$), conditional on the fitted pipelines, calibration maps and masks. A dagger ($^{\dagger}$) marks pipelines with a Platt map in the native pathway.

\section{Model provenance and evaluation checks}
\label{sec:provenance}

Only models consistent with the five fixed partitions of each dataset were analysed. On PhysioNet 2019, all ten pipelines were trained on these partitions, and PrimeNet was fine-tuned from an encoder pre-trained on the training partition only. On eICU, training-partition membership was recorded directly for some models, including PrimeNet, and otherwise reconstructed from the training sources. The reconstruction reproduced the partitions in exact order for the six study-built pipelines and for PrimeNet, ViTST and SAITS+GRU, but it is conditional evidence where no direct record of a training run exists. RAINDROP uses a non-trainable tensor at inference that its default saved state omits. The eICU RAINDROP models were therefore rebuilt from the recorded initialization with this tensor stored; they reproduce their own predictions exactly in an independent process and form a separate lineage from the other eICU models.

All 100 models (two datasets, ten pipelines, five replicates) were evaluated on all 168 scenarios under four probability maps, giving 67,200 sets of metrics. Metrics of all 16,800 pipeline--scenario evaluations were recomputed from the stored predictions and matched the recorded values, and the masks confirmed that operators removed only recorded entries. For one eICU GRU-D scenario, average precision from rounded probabilities differed from the logit-based value in the fifth decimal because of ties; the logit-based value is reported. The bootstrap pooled 21,713 PhysioNet 2019 records and 53,021 eICU patients, and no draw lacked either outcome class.

\section{Variable groups and pipeline settings}
\label{sec:settings}

Tables~\ref{tab:S2} and~\ref{tab:SupplementaryS1} list the variable groups and the settings of the adapted pipelines; main Section~\ref{sec:implementation} describes the others.

\raggedbottom
\setlength{\intextsep}{2pt}
\begin{table}[H]
\renewcommand{\arraystretch}{1}
\centering
\caption{Variable groups. Indices: zero-based positions in the processed feature order. With round-half-to-even, laboratory dropout at $q=0.25$, 0.5 and 0.75 removes 6, 13 and 20 of 26 variables on PhysioNet 2019 and 6, 12 and 18 of 24 on eICU; vital-sign dropout removes 2, 4 and 6 of 8 and 3, 6 and 9 of 12.}
\label{tab:S2}
\fontsize{7.6}{9.1}\selectfont
\begin{tabularx}{\textwidth}{@{}lrl>{\raggedright\arraybackslash}X@{}}
\toprule
Group & Size & Indices & Variables \\
\midrule
\multicolumn{4}{@{}l}{\textit{PhysioNet 2019}} \\
Vital-sign & 8 & 0--7 & HR, O2Sat, Temp, SBP, MAP, DBP, Resp, EtCO2 \\
Laboratory & 26 & 8--33 & BaseExcess, HCO3, FiO2, pH, PaCO2, SaO2, AST, BUN, Alkalinephos, Calcium, Chloride, Creatinine, Bilirubin\_direct, Glucose, Lactate, Magnesium, Phosphate, Potassium, Bilirubin\_total, TroponinI, Hct, Hgb, PTT, WBC, Fibrinogen, Platelets \\
Static/context & 6 & 34--39 & Age, Gender, Unit1, Unit2, HospAdmTime, ICULOS \\
\addlinespace[1.5pt]
\multicolumn{4}{@{}l}{\textit{eICU}} \\
Vital-sign & 12 & 5--16 & temperature, sao2, heartrate, respiration, cvp, etco2, systemicsystolic, systemicdiastolic, systemicmean, noninvasivesystolic, noninvasivediastolic, noninvasivemean \\
Laboratory & 24 & 17--40 & albumin, bicarbonate, bilirubin, bun, calcium, creatinine, chloride, glucose, hct, hgb, wbc, platelets, potassium, sodium, magnesium, phosphate, lactate, ast, alt, alkaline\_phos, pao2, paco2, ph, fio2 \\
Static/context & 5 & 0--4 & age, admissionheight, admissionweight, gender\_male, gender\_female \\
\bottomrule
\end{tabularx}
\end{table}

\vspace{5pt}

\begin{table}[H]
\renewcommand{\arraystretch}{1}
\centering
\caption{Settings of the four adapted pipelines. Learning rates, batch sizes and epochs marked $^{\mathrm{a}}$ apply to PhysioNet 2019; the eICU learning rates and batch sizes are not documented. ND: not documented; --: not reported. $F$: number of variables. On PhysioNet 2019, the imputer reached its epoch limit for seeds 2026 and 2028.}
\label{tab:SupplementaryS1}
\fontsize{7.6}{9.1}\selectfont
\setlength{\tabcolsep}{4pt}
\begin{tabularx}{\textwidth}{@{}l*{3}{>{\raggedright\arraybackslash\hsize=0.97\hsize}X}>{\raggedright\arraybackslash\hsize=1.09\hsize}X@{}}
\toprule
Setting & RAINDROP & PrimeNet & ViTST & SAITS+GRU \\
\midrule
Architecture & Raindrop-v2 graph network & Encoder, mean-pooling classifier & ViT-base & SAITS imputer, GRU classifier \\
Input & Values and masks & Three temporal segments & $224\times224\times3$ image & 24 steps, $F$ variables \\
Layers; heads & 2; 2 & --; 1 & 12; 12 & 2 groups; 4 (imputer) \\
Width & Model $4F$, hidden $8F$ & Hidden and time 128 & 768, intermediate 3,072 & 256, inner 128, key/value 64 \\
Dropout & 0.2 & -- & -- & 0.1 (imputer) \\
\addlinespace[1.5pt]
Auxiliary training & None & Masking, 5\% per segment & None & Masked imputation, rate 0.1 \\
Class weighting & ND & Yes & -- & Yes \\
Optimizer & Adam & -- & AdamW & Adam \\
Learning rate & $10^{-4}$, plateau decay 0.1 & $10^{-4}$ & $2\times10^{-5}$ $^{\mathrm{a}}$ & $10^{-3}$ $^{\mathrm{a}}$ \\
Weight decay & -- & 0 (classifier) & $10^{-4}$ & $10^{-4}$ (classifier) \\
Batch size & 128 & 128 & 32$^{\mathrm{a}}$ & 256$^{\mathrm{a}}$ \\
Epochs & 20 & $\leq$2,000, patience 20 & 8 & 60 (imputer), 40 (classifier)$^{\mathrm{a}}$ \\
Gradient clipping & -- & 5 (classifier) & -- & -- \\
\bottomrule
\end{tabularx}
\end{table}

\vspace{5pt}

\clearpage
\section{Realized removal}

\begin{table}[H]
\renewcommand{\arraystretch}{1.2}
\centering
\caption{Realized removal fraction (Eq.~\ref{eq:realized_removal} of the main text), mean (SD) over five replicates. Group: share of the recorded entries of the targeted group that is removed. Entry-wise removal is not listed because its realized fraction equalled $q$ to within 0.0001 at every severity. Time-block lengths were 2, 5, 7, 10, 12, 14, 17, 19 and 22 hours.}
\label{tab:S3}
\scriptsize
\setlength{\tabcolsep}{2pt}
\begin{tabular*}{\textwidth}{@{\extracolsep{\fill}}lcccc@{}}
\toprule
 & \multicolumn{2}{c}{Feature block} & \multicolumn{2}{c}{Time block} \\
\cmidrule(lr){2-3}\cmidrule(l){4-5}
$q$ & PhysioNet 2019 & eICU & PhysioNet 2019 & eICU \\
\midrule
0.1 & 0.1000 (0.0001) & 0.0978 (0.0001) & 0.0843 (0.0001) & 0.0832 (0.0001) \\
0.2 & 0.1998 (0.0002) & 0.1953 (0.0002) & 0.2126 (0.0001) & 0.2082 (0.0001) \\
0.3 & 0.2995 (0.0002) & 0.2928 (0.0002) & 0.2989 (0.0003) & 0.2920 (0.0002) \\
0.4 & 0.3996 (0.0001) & 0.3905 (0.0003) & 0.4289 (0.0003) & 0.4176 (0.0001) \\
0.5 & 0.4994 (0.0002) & 0.4884 (0.0003) & 0.5158 (0.0003) & 0.5014 (0.0001) \\
0.6 & 0.6001 (0.0002) & 0.6102 (0.0002) & 0.6011 (0.0004) & 0.5848 (0.0003) \\
0.7 & 0.7002 (0.0002) & 0.7072 (0.0002) & 0.7272 (0.0004) & 0.7094 (0.0002) \\
0.8 & 0.8003 (0.0001) & 0.8047 (0.0001) & 0.8097 (0.0004) & 0.7918 (0.0002) \\
0.9 & 0.8998 (0.0001) & 0.9026 (0.0001) & 0.9303 (0.0002) & 0.9155 (0.0001) \\
\bottomrule
\end{tabular*}\par\vspace{8pt}
\begin{tabular*}{\textwidth}{@{\extracolsep{\fill}}lcccccccc@{}}
\toprule
 & \multicolumn{4}{c}{Laboratory dropout} & \multicolumn{4}{c}{Vital-sign dropout} \\
\cmidrule(lr){2-5}\cmidrule(l){6-9}
 & \multicolumn{2}{c}{PhysioNet 2019} & \multicolumn{2}{c}{eICU} & \multicolumn{2}{c}{PhysioNet 2019} & \multicolumn{2}{c}{eICU} \\
\cmidrule(lr){2-3}\cmidrule(lr){4-5}\cmidrule(lr){6-7}\cmidrule(l){8-9}
$q$ & All & Group & All & Group & All & Group & All & Group \\
\midrule
0.25 & 0.0300 (0.0003) & 0.2462 & 0.0246 (0.0001) & 0.2516 & 0.1106 (0.0002) & 0.2487 & 0.1256 (0.0002) & 0.2533 \\
0.5 & 0.0608 (0.0007) & 0.4994 & 0.0490 (0.0002) & 0.5006 & 0.2260 (0.0006) & 0.5081 & 0.2495 (0.0005) & 0.5032 \\
0.75 & 0.0925 (0.0011) & 0.7602 & 0.0734 (0.0003) & 0.7500 & 0.3327 (0.0010) & 0.7478 & 0.3782 (0.0006) & 0.7628 \\
1 & 0.1217 (0.0014) & 1.0000 & 0.0979 (0.0004) & 1.0000 & 0.4449 (0.0013) & 1.0000 & 0.4958 (0.0008) & 1.0000 \\
\bottomrule
\end{tabular*}
\end{table}

\vspace{5pt}

\section{Bootstrap intervals and pairwise contrasts}

\begin{table}[H]
\renewcommand{\arraystretch}{1.2}
\centering
\caption{Discrimination endpoints with pointwise 95\% bootstrap intervals. Intervals for mean-stress AUPRC are given in main Table~\ref{tab:main_results}. Worst stress is recomputed in every bootstrap replicate.}
\label{tab:S4}
\scriptsize
\begin{tabular*}{\textwidth}{@{\extracolsep{\fill}}lcccc@{}}
\toprule
Pipeline & Clean AUPRC & Worst-stress AUPRC & Clean-to-worst gap & Mean-stress AUROC \\
\midrule
\multicolumn{5}{@{}l}{\textit{PhysioNet 2019}} \\
GRU-D & 0.1577 [0.1417, 0.1800] & 0.0626 [0.0587, 0.0695] & 0.0951 [0.0799, 0.1135] & 0.7475 [0.7377, 0.7578] \\
GRU-D+Aug & 0.1536 [0.1383, 0.1755] & 0.0680 [0.0640, 0.0763] & 0.0856 [0.0715, 0.1032] & 0.7659 [0.7549, 0.7769] \\
Aug-GRU & 0.1489 [0.1353, 0.1714] & 0.0676 [0.0637, 0.0759] & 0.0813 [0.0686, 0.0980] & 0.7668 [0.7556, 0.7772] \\
GRU-REx & 0.1542 [0.1398, 0.1771] & 0.0705 [0.0654, 0.0782] & 0.0837 [0.0710, 0.1025] & 0.7701 [0.7592, 0.7806] \\
Aug-REx-GRU & 0.1553 [0.1406, 0.1793] & 0.0707 [0.0660, 0.0789] & 0.0846 [0.0712, 0.1034] & 0.7672 [0.7563, 0.7777] \\
Aug-Transformer & 0.1616 [0.1463, 0.1840] & 0.0581 [0.0544, 0.0650] & 0.1034 [0.0885, 0.1226] & 0.7637 [0.7532, 0.7740] \\
\addlinespace[2.5pt]
RAINDROP & 0.1070 [0.0978, 0.1228] & 0.0532 [0.0503, 0.0590] & 0.0539 [0.0454, 0.0659] & 0.7069 [0.6962, 0.7169] \\
PrimeNet$^{\dagger}$ & 0.1398 [0.1264, 0.1611] & 0.0534 [0.0502, 0.0590] & 0.0864 [0.0733, 0.1049] & 0.7160 [0.7058, 0.7267] \\
ViTST$^{\dagger}$ & 0.1472 [0.1334, 0.1692] & 0.0638 [0.0594, 0.0711] & 0.0834 [0.0717, 0.1013] & 0.7394 [0.7281, 0.7508] \\
SAITS+GRU$^{\dagger}$ & 0.1225 [0.1113, 0.1397] & 0.0615 [0.0577, 0.0690] & 0.0610 [0.0515, 0.0736] & 0.7258 [0.7135, 0.7384] \\
\addlinespace
\multicolumn{5}{@{}l}{\textit{eICU}} \\
GRU-D & 0.4349 [0.4199, 0.4503] & 0.1417 [0.1376, 0.1473] & 0.2932 [0.2798, 0.3056] & 0.7885 [0.7833, 0.7939] \\
GRU-D+Aug & 0.4458 [0.4309, 0.4619] & 0.1925 [0.1863, 0.2003] & 0.2533 [0.2415, 0.2648] & 0.8139 [0.8088, 0.8194] \\
Aug-GRU & 0.4398 [0.4248, 0.4559] & 0.1927 [0.1867, 0.2009] & 0.2471 [0.2349, 0.2585] & 0.8116 [0.8060, 0.8172] \\
GRU-REx & 0.4387 [0.4242, 0.4546] & 0.1917 [0.1858, 0.1999] & 0.2470 [0.2349, 0.2585] & 0.8107 [0.8053, 0.8164] \\
Aug-REx-GRU & 0.4410 [0.4261, 0.4566] & 0.1942 [0.1882, 0.2025] & 0.2467 [0.2342, 0.2580] & 0.8127 [0.8074, 0.8183] \\
Aug-Transformer & 0.4267 [0.4118, 0.4431] & 0.1850 [0.1793, 0.1929] & 0.2417 [0.2294, 0.2534] & 0.8076 [0.8023, 0.8130] \\
\addlinespace[2.5pt]
RAINDROP & 0.3839 [0.3696, 0.4005] & 0.1587 [0.1538, 0.1656] & 0.2252 [0.2138, 0.2369] & 0.7722 [0.7666, 0.7782] \\
PrimeNet$^{\dagger}$ & 0.4126 [0.3977, 0.4291] & 0.1503 [0.1460, 0.1563] & 0.2622 [0.2492, 0.2754] & 0.7866 [0.7811, 0.7921] \\
ViTST$^{\dagger}$ & 0.4041 [0.3896, 0.4198] & 0.1525 [0.1484, 0.1589] & 0.2515 [0.2389, 0.2638] & 0.7895 [0.7843, 0.7947] \\
SAITS+GRU$^{\dagger}$ & 0.4205 [0.4055, 0.4367] & 0.1664 [0.1611, 0.1737] & 0.2541 [0.2421, 0.2656] & 0.7879 [0.7822, 0.7939] \\
\bottomrule
\end{tabular*}
\end{table}

\vspace{5pt}

\clearpage
\begin{table}[H]
\renewcommand{\arraystretch}{1}
\centering
\caption{Change in mean-stress NLL and ECE$_{10}$ under the common Platt map relative to the raw sigmoid, with pointwise 95\% bootstrap intervals. Negative values favour the Platt map. On eICU, the common map also improved on the native map of ViTST (NLL $-0.0191$ [$-0.0206$, $-0.0176$]; ECE$_{10}$ $-0.0191$ [$-0.0198$, $-0.0174$]) and coincided with the native maps of PrimeNet and SAITS+GRU.}
\label{tab:S8}
\scriptsize
\begin{tabular*}{\textwidth}{@{\extracolsep{\fill}}lcccc@{}}
\toprule
 & \multicolumn{2}{c}{PhysioNet 2019} & \multicolumn{2}{c}{eICU} \\
\cmidrule(lr){2-3}\cmidrule(l){4-5}
Pipeline & NLL & ECE$_{10}$ & NLL & ECE$_{10}$ \\
\midrule
GRU-D & $-$0.2213 [$-$0.2295, $-$0.2132] & $-$0.1772 [$-$0.1812, $-$0.1720] & $-$0.2979 [$-$0.3034, $-$0.2923] & $-$0.2451 [$-$0.2469, $-$0.2419] \\
GRU-D+Aug & $-$0.2197 [$-$0.2278, $-$0.2114] & $-$0.1837 [$-$0.1874, $-$0.1783] & $-$0.2417 [$-$0.2472, $-$0.2362] & $-$0.2372 [$-$0.2396, $-$0.2327] \\
Aug-GRU & $-$0.2649 [$-$0.2744, $-$0.2556] & $-$0.2232 [$-$0.2273, $-$0.2179] & $-$0.2363 [$-$0.2422, $-$0.2308] & $-$0.2330 [$-$0.2357, $-$0.2284] \\
GRU-REx & $-$0.2289 [$-$0.2374, $-$0.2203] & $-$0.2057 [$-$0.2094, $-$0.2004] & $-$0.1845 [$-$0.1895, $-$0.1794] & $-$0.1958 [$-$0.1981, $-$0.1912] \\
Aug-REx-GRU & $-$0.2651 [$-$0.2739, $-$0.2563] & $-$0.2235 [$-$0.2270, $-$0.2182] & $-$0.2016 [$-$0.2070, $-$0.1964] & $-$0.2074 [$-$0.2097, $-$0.2029] \\
Aug-Transformer & $-$0.2978 [$-$0.3078, $-$0.2880] & $-$0.2468 [$-$0.2508, $-$0.2416] & $-$0.2040 [$-$0.2093, $-$0.1987] & $-$0.2167 [$-$0.2198, $-$0.2121] \\
\addlinespace[2.5pt]
RAINDROP & $-$0.1353 [$-$0.1444, $-$0.1265] & $-$0.1525 [$-$0.1568, $-$0.1479] & $-$0.1265 [$-$0.1319, $-$0.1211] & $-$0.1510 [$-$0.1554, $-$0.1460] \\
PrimeNet$^{\dagger}$ & $-$0.2564 [$-$0.2636, $-$0.2493] & $-$0.1736 [$-$0.1767, $-$0.1695] & $-$0.2847 [$-$0.2906, $-$0.2789] & $-$0.2602 [$-$0.2623, $-$0.2563] \\
ViTST$^{\dagger}$ & $-$0.0877 [$-$0.0926, $-$0.0830] & $-$0.0758 [$-$0.0794, $-$0.0715] & $-$0.1580 [$-$0.1625, $-$0.1536] & $-$0.1909 [$-$0.1940, $-$0.1867] \\
SAITS+GRU$^{\dagger}$ & $-$0.2075 [$-$0.2157, $-$0.1995] & $-$0.1806 [$-$0.1851, $-$0.1752] & $-$0.1996 [$-$0.2049, $-$0.1942] & $-$0.2140 [$-$0.2173, $-$0.2092] \\
\bottomrule
\end{tabular*}
\end{table}

\vspace{5pt}

\begin{table}[H]
\renewcommand{\arraystretch}{1}
\centering
\caption{Pairwise contrasts of mean-stress AUPRC (pipeline A minus pipeline B) with 95\% bootstrap intervals. Positive values favour pipeline A. Simultaneous intervals cover the 45 contrasts of a dataset and use the 95th percentile of the maximum absolute standardized centred contrast as critical value (3.140 for PhysioNet 2019, 3.106 for eICU). An asterisk marks simultaneous intervals that exclude zero.}
\label{tab:S5}
\scriptsize
\setlength{\tabcolsep}{2.5pt}
\begin{tabular*}{\textwidth}{@{\extracolsep{\fill}}llcccccc@{}}
\toprule
 & & \multicolumn{3}{c}{PhysioNet 2019} & \multicolumn{3}{c}{eICU} \\
\cmidrule(lr){3-5}\cmidrule(l){6-8}
A & B & Estimate & Pointwise & Simultaneous & Estimate & Pointwise & Simultaneous \\
\midrule
\mbox{GRU-D} & GRU-D+Aug & $-$0.0097 & [$-$0.0152, $-$0.0048] & [$-$0.0179, $-$0.0015]* & $-$0.0398 & [$-$0.0435, $-$0.0362] & [$-$0.0455, $-$0.0341]* \\
 & Aug-GRU & $-$0.0086 & [$-$0.0153, $-$0.0022] & [$-$0.0191, 0.0018]\phantom{*} & $-$0.0366 & [$-$0.0416, $-$0.0318] & [$-$0.0443, $-$0.0289]* \\
 & GRU-REx & $-$0.0112 & [$-$0.0184, $-$0.0048] & [$-$0.0218, $-$0.0005]* & $-$0.0342 & [$-$0.0390, $-$0.0295] & [$-$0.0417, $-$0.0267]* \\
 & Aug-REx-GRU & $-$0.0114 & [$-$0.0185, $-$0.0052] & [$-$0.0220, $-$0.0008]* & $-$0.0369 & [$-$0.0416, $-$0.0322] & [$-$0.0445, $-$0.0293]* \\
 & Aug-Transformer & $-$0.0127 & [$-$0.0201, $-$0.0062] & [$-$0.0238, $-$0.0016]* & $-$0.0256 & [$-$0.0308, $-$0.0207] & [$-$0.0337, $-$0.0176]* \\
 & RAINDROP & 0.0283 & [0.0199, 0.0382] & [0.0140, 0.0426]* & 0.0226 & [0.0159, 0.0287] & [0.0126, 0.0326]* \\
 & PrimeNet & 0.0111 & [0.0025, 0.0198] & [$-$0.0028, 0.0251]\phantom{*} & 0.0004 & [$-$0.0044, 0.0053] & [$-$0.0072, 0.0081]\phantom{*} \\
 & ViTST & $-$0.0018 & [$-$0.0112, 0.0069] & [$-$0.0164, 0.0127]\phantom{*} & 0.0076 & [0.0007, 0.0135] & [$-$0.0025, 0.0177]\phantom{*} \\
 & SAITS+GRU & 0.0157 & [0.0087, 0.0233] & [0.0039, 0.0275]* & $-$0.0123 & [$-$0.0180, $-$0.0067] & [$-$0.0213, $-$0.0034]* \\
\addlinespace[2.5pt]
GRU-D+Aug & Aug-GRU & 0.0011 & [$-$0.0054, 0.0075] & [$-$0.0094, 0.0116]\phantom{*} & 0.0032 & [$-$0.0008, 0.0071] & [$-$0.0031, 0.0095]\phantom{*} \\
 & GRU-REx & $-$0.0014 & [$-$0.0085, 0.0053] & [$-$0.0124, 0.0095]\phantom{*} & 0.0056 & [0.0017, 0.0096] & [$-$0.0007, 0.0120]\phantom{*} \\
 & Aug-REx-GRU & $-$0.0017 & [$-$0.0088, 0.0050] & [$-$0.0126, 0.0093]\phantom{*} & 0.0029 & [$-$0.0010, 0.0070] & [$-$0.0035, 0.0093]\phantom{*} \\
 & Aug-Transformer & $-$0.0030 & [$-$0.0101, 0.0036] & [$-$0.0140, 0.0081]\phantom{*} & 0.0142 & [0.0098, 0.0185] & [0.0071, 0.0213]* \\
 & RAINDROP & 0.0380 & [0.0289, 0.0488] & [0.0224, 0.0537]* & 0.0624 & [0.0558, 0.0685] & [0.0523, 0.0725]* \\
 & PrimeNet & 0.0209 & [0.0116, 0.0307] & [0.0058, 0.0359]* & 0.0403 & [0.0353, 0.0454] & [0.0323, 0.0482]* \\
 & ViTST & 0.0079 & [$-$0.0013, 0.0169] & [$-$0.0066, 0.0224]\phantom{*} & 0.0474 & [0.0406, 0.0534] & [0.0374, 0.0574]* \\
 & SAITS+GRU & 0.0254 & [0.0180, 0.0339] & [0.0127, 0.0381]* & 0.0275 & [0.0219, 0.0329] & [0.0189, 0.0360]* \\
\addlinespace[2.5pt]
Aug-GRU & GRU-REx & $-$0.0025 & [$-$0.0059, 0.0005] & [$-$0.0077, 0.0026]\phantom{*} & 0.0024 & [0.0003, 0.0047] & [$-$0.0010, 0.0059]\phantom{*} \\
 & Aug-REx-GRU & $-$0.0027 & [$-$0.0063, 0.0005] & [$-$0.0083, 0.0028]\phantom{*} & $-$0.0003 & [$-$0.0023, 0.0019] & [$-$0.0035, 0.0029]\phantom{*} \\
 & Aug-Transformer & $-$0.0041 & [$-$0.0099, 0.0015] & [$-$0.0133, 0.0052]\phantom{*} & 0.0110 & [0.0069, 0.0150] & [0.0045, 0.0174]* \\
 & RAINDROP & 0.0369 & [0.0282, 0.0470] & [0.0221, 0.0518]* & 0.0592 & [0.0531, 0.0649] & [0.0497, 0.0687]* \\
 & PrimeNet & 0.0198 & [0.0105, 0.0299] & [0.0043, 0.0352]* & 0.0370 & [0.0318, 0.0426] & [0.0283, 0.0458]* \\
 & ViTST & 0.0068 & [$-$0.0008, 0.0143] & [$-$0.0055, 0.0191]\phantom{*} & 0.0442 & [0.0374, 0.0500] & [0.0342, 0.0542]* \\
 & SAITS+GRU & 0.0244 & [0.0176, 0.0322] & [0.0125, 0.0362]* & 0.0243 & [0.0196, 0.0291] & [0.0167, 0.0318]* \\
\addlinespace[2.5pt]
GRU-REx & Aug-REx-GRU & $-$0.0002 & [$-$0.0033, 0.0028] & [$-$0.0051, 0.0047]\phantom{*} & $-$0.0027 & [$-$0.0047, $-$0.0007] & [$-$0.0059, 0.0004]\phantom{*} \\
 & Aug-Transformer & $-$0.0015 & [$-$0.0076, 0.0045] & [$-$0.0111, 0.0080]\phantom{*} & 0.0086 & [0.0043, 0.0126] & [0.0020, 0.0151]* \\
 & RAINDROP & 0.0395 & [0.0304, 0.0499] & [0.0240, 0.0550]* & 0.0568 & [0.0506, 0.0623] & [0.0473, 0.0663]* \\
 & PrimeNet & 0.0223 & [0.0126, 0.0326] & [0.0063, 0.0383]* & 0.0346 & [0.0293, 0.0403] & [0.0259, 0.0433]* \\
 & ViTST & 0.0093 & [0.0013, 0.0172] & [$-$0.0037, 0.0223]\phantom{*} & 0.0418 & [0.0350, 0.0475] & [0.0319, 0.0517]* \\
 & SAITS+GRU & 0.0269 & [0.0195, 0.0355] & [0.0141, 0.0396]* & 0.0218 & [0.0169, 0.0266] & [0.0143, 0.0294]* \\
\addlinespace[2.5pt]
Aug-REx-GRU & Aug-Transformer & $-$0.0013 & [$-$0.0076, 0.0052] & [$-$0.0115, 0.0088]\phantom{*} & 0.0113 & [0.0071, 0.0153] & [0.0048, 0.0177]* \\
 & RAINDROP & 0.0397 & [0.0305, 0.0506] & [0.0239, 0.0555]* & 0.0595 & [0.0532, 0.0652] & [0.0498, 0.0691]* \\
 & PrimeNet & 0.0225 & [0.0133, 0.0326] & [0.0071, 0.0380]* & 0.0373 & [0.0322, 0.0428] & [0.0288, 0.0459]* \\
 & ViTST & 0.0095 & [0.0012, 0.0180] & [$-$0.0041, 0.0231]\phantom{*} & 0.0445 & [0.0375, 0.0503] & [0.0345, 0.0545]* \\
 & SAITS+GRU & 0.0271 & [0.0195, 0.0361] & [0.0140, 0.0401]* & 0.0246 & [0.0197, 0.0292] & [0.0170, 0.0321]* \\
\addlinespace[2.5pt]
Aug-Transformer & RAINDROP & 0.0410 & [0.0330, 0.0512] & [0.0263, 0.0557]* & 0.0482 & [0.0427, 0.0535] & [0.0395, 0.0569]* \\
 & PrimeNet & 0.0238 & [0.0149, 0.0332] & [0.0090, 0.0387]* & 0.0261 & [0.0212, 0.0313] & [0.0181, 0.0341]* \\
 & ViTST & 0.0109 & [0.0030, 0.0191] & [$-$0.0020, 0.0237]\phantom{*} & 0.0332 & [0.0270, 0.0389] & [0.0237, 0.0427]* \\
 & SAITS+GRU & 0.0284 & [0.0216, 0.0369] & [0.0160, 0.0408]* & 0.0133 & [0.0085, 0.0184] & [0.0055, 0.0211]* \\
\addlinespace[2.5pt]
RAINDROP & PrimeNet & $-$0.0172 & [$-$0.0269, $-$0.0090] & [$-$0.0316, $-$0.0027]* & $-$0.0222 & [$-$0.0284, $-$0.0156] & [$-$0.0322, $-$0.0121]* \\
 & ViTST & $-$0.0302 & [$-$0.0406, $-$0.0215] & [$-$0.0455, $-$0.0148]* & $-$0.0150 & [$-$0.0217, $-$0.0088] & [$-$0.0253, $-$0.0047]* \\
 & SAITS+GRU & $-$0.0126 & [$-$0.0200, $-$0.0060] & [$-$0.0238, $-$0.0014]* & $-$0.0349 & [$-$0.0402, $-$0.0297] & [$-$0.0433, $-$0.0265]* \\
\addlinespace[2.5pt]
PrimeNet & ViTST & $-$0.0130 & [$-$0.0236, $-$0.0029] & [$-$0.0297, 0.0037]\phantom{*} & 0.0072 & [0.0003, 0.0138] & [$-$0.0035, 0.0178]\phantom{*} \\
 & SAITS+GRU & 0.0046 & [$-$0.0033, 0.0135] & [$-$0.0091, 0.0182]\phantom{*} & $-$0.0128 & [$-$0.0185, $-$0.0074] & [$-$0.0217, $-$0.0038]* \\
\addlinespace[2.5pt]
ViTST & SAITS+GRU & 0.0176 & [0.0095, 0.0271] & [0.0033, 0.0319]* & $-$0.0199 & [$-$0.0263, $-$0.0127] & [$-$0.0309, $-$0.0090]* \\
\bottomrule
\end{tabular*}
\end{table}

\vspace{5pt}

\clearpage
\section{Calibration analyses}

\begin{table}[H]
\renewcommand{\arraystretch}{1.12}
\centering
\caption{Clean and mean-stress NLL and ECE$_{10}$ for the raw sigmoid (Raw), temperature scaling (Temp.) and intercept-only recalibration (Int.). Results for the common Platt map are given in main Table~\ref{tab:probability}. The maps were fitted on the clean calibration partition by minimizing NLL with L-BFGS-B (Platt slope $a\geq10^{-8}$); all 300 fits converged, none at the bound.}
\label{tab:S6}
\scriptsize
\setlength{\tabcolsep}{2pt}
\begin{tabular*}{\textwidth}{@{\extracolsep{\fill}}l*{12}{c}@{}}
\toprule
 & \multicolumn{6}{c}{NLL} & \multicolumn{6}{c}{ECE$_{10}$} \\
\cmidrule(lr){2-7}\cmidrule(l){8-13}
 & \multicolumn{3}{c}{Clean} & \multicolumn{3}{c}{Mean stress} & \multicolumn{3}{c}{Clean} & \multicolumn{3}{c}{Mean stress} \\
\cmidrule(lr){2-4}\cmidrule(lr){5-7}\cmidrule(lr){8-10}\cmidrule(l){11-13}
Pipeline & Raw & Temp. & Int. & Raw & Temp. & Int. & Raw & Temp. & Int. & Raw & Temp. & Int. \\
\midrule
\multicolumn{13}{@{}l}{\textit{PhysioNet 2019} (NLL$_0$ = 0.1683)\textit{}} \\
\mbox{GRU-D} & 0.4963 & 0.4792 & 0.1457 & 0.3856 & 0.3825 & 0.1817 & 0.2726 & 0.2918 & 0.0124 & 0.1924 & 0.2163 & 0.0229 \\
GRU-D+Aug & 0.4628 & 0.4547 & 0.1471 & 0.3786 & 0.3766 & 0.1727 & 0.2562 & 0.2689 & 0.0129 & 0.1963 & 0.2102 & 0.0201 \\
Aug-GRU & 0.5721 & 0.5518 & 0.1438 & 0.4291 & 0.4365 & 0.1682 & 0.3326 & 0.3487 & 0.0054 & 0.2385 & 0.2677 & 0.0168 \\
GRU-REx & 0.4600 & 0.4592 & 0.1420 & 0.3857 & 0.3864 & 0.1604 & 0.2716 & 0.2745 & 0.0055 & 0.2177 & 0.2208 & 0.0143 \\
Aug-REx-GRU & 0.4913 & 0.4831 & 0.1441 & 0.4209 & 0.4235 & 0.1611 & 0.2815 & 0.2938 & 0.0080 & 0.2346 & 0.2519 & 0.0149 \\
Aug-Transformer & 0.6155 & 0.5836 & 0.1414 & 0.4653 & 0.4703 & 0.1678 & 0.3629 & 0.3768 & 0.0040 & 0.2619 & 0.2951 & 0.0153 \\
\addlinespace[2.5pt]
RAINDROP & 0.5532 & 0.5423 & 0.1503 & 0.3355 & 0.3468 & 0.1991 & 0.3429 & 0.3423 & 0.0031 & 0.1757 & 0.1878 & 0.0233 \\
PrimeNet$^{\dagger}$ & 0.4188 & 0.3957 & 0.1638 & 0.4218 & 0.3863 & 0.2099 & 0.2048 & 0.2246 & 0.0212 & 0.1853 & 0.1987 & 0.0293 \\
ViTST$^{\dagger}$ & 0.2883 & 0.2704 & 0.1717 & 0.2443 & 0.2229 & 0.1926 & 0.1319 & 0.1200 & 0.0207 & 0.0881 & 0.0774 & 0.0267 \\
SAITS+GRU$^{\dagger}$ & 0.5072 & 0.4932 & 0.1537 & 0.3740 & 0.3650 & 0.1827 & 0.2888 & 0.2943 & 0.0108 & 0.1959 & 0.2010 & 0.0209 \\
\addlinespace
\multicolumn{13}{@{}l}{\textit{eICU} (NLL$_0$ = 0.3086)\textit{}} \\
\mbox{GRU-D} & 0.4628 & 0.4585 & 0.2312 & 0.5621 & 0.5467 & 0.2703 & 0.2308 & 0.2402 & 0.0107 & 0.2715 & 0.2785 & 0.0335 \\
GRU-D+Aug & 0.4907 & 0.4835 & 0.2276 & 0.4897 & 0.4886 & 0.2490 & 0.2526 & 0.2631 & 0.0069 & 0.2500 & 0.2627 & 0.0145 \\
Aug-GRU & 0.4995 & 0.4914 & 0.2310 & 0.4858 & 0.4873 & 0.2516 & 0.2556 & 0.2677 & 0.0098 & 0.2475 & 0.2637 & 0.0180 \\
GRU-REx & 0.4357 & 0.4309 & 0.2317 & 0.4337 & 0.4335 & 0.2520 & 0.2119 & 0.2168 & 0.0114 & 0.2087 & 0.2153 & 0.0183 \\
Aug-REx-GRU & 0.4585 & 0.4552 & 0.2306 & 0.4508 & 0.4519 & 0.2516 & 0.2301 & 0.2380 & 0.0090 & 0.2213 & 0.2315 & 0.0179 \\
Aug-Transformer & 0.4711 & 0.4681 & 0.2330 & 0.4554 & 0.4592 & 0.2526 & 0.2402 & 0.2480 & 0.0091 & 0.2321 & 0.2425 & 0.0174 \\
\addlinespace[2.5pt]
RAINDROP & 0.4962 & 0.4952 & 0.2434 & 0.4041 & 0.4064 & 0.2803 & 0.2611 & 0.2630 & 0.0069 & 0.1837 & 0.1874 & 0.0343 \\
PrimeNet$^{\dagger}$ & 0.5130 & 0.5085 & 0.2371 & 0.5456 & 0.5394 & 0.2628 & 0.2671 & 0.2774 & 0.0073 & 0.2779 & 0.2880 & 0.0207 \\
ViTST$^{\dagger}$ & 0.4144 & 0.3545 & 0.2487 & 0.4192 & 0.3589 & 0.2662 & 0.2168 & 0.1409 & 0.0310 & 0.2100 & 0.1288 & 0.0289 \\
SAITS+GRU$^{\dagger}$ & 0.4830 & 0.4793 & 0.2359 & 0.4580 & 0.4618 & 0.2605 & 0.2478 & 0.2550 & 0.0091 & 0.2312 & 0.2418 & 0.0201 \\
\bottomrule
\end{tabular*}
\end{table}

\vspace{5pt}

\begin{table}[H]
\renewcommand{\arraystretch}{1.12}
\centering
\caption{Fitted calibration coefficients, mean (SD). Expected: offset implied by class weighting alone, $-\log w_+$ at the cohort prevalence.}
\label{tab:S7}
\scriptsize
\begin{tabular*}{\textwidth}{@{\extracolsep{\fill}}lcccc@{}}
\toprule
 & \multicolumn{2}{c}{Platt} & Temperature & Intercept-only \\
\cmidrule(lr){2-3}
Pipeline & $a$ & $b$ & $a$ & $b$ \\
\midrule
\multicolumn{5}{@{}l}{\textit{PhysioNet 2019}} \\
GRU-D & 0.688 (0.094) & $-$2.996 (0.208) & 0.720 (0.132) & $-$3.243 (0.221) \\
GRU-D+Aug & 0.713 (0.149) & $-$2.913 (0.202) & 0.833 (0.193) & $-$3.118 (0.195) \\
Aug-GRU & 0.916 (0.182) & $-$3.254 (0.241) & 0.689 (0.146) & $-$3.321 (0.173) \\
GRU-REx & 0.865 (0.081) & $-$2.935 (0.051) & 0.962 (0.078) & $-$3.010 (0.077) \\
Aug-REx-GRU & 0.815 (0.154) & $-$3.023 (0.326) & 0.808 (0.146) & $-$3.110 (0.306) \\
Aug-Transformer & 1.035 (0.182) & $-$3.415 (0.303) & 0.604 (0.218) & $-$3.389 (0.242) \\
\addlinespace[2.5pt]
RAINDROP & 1.009 (0.090) & $-$3.099 (0.205) & 0.905 (0.352) & $-$3.088 (0.199) \\
PrimeNet$^{\dagger}$ & 0.495 (0.175) & $-$2.684 (0.128) & 0.700 (0.173) & $-$3.018 (0.208) \\
ViTST$^{\dagger}$ & 0.576 (0.183) & $-$2.192 (0.423) & 1.010 (0.296) & $-$1.966 (0.720) \\
SAITS+GRU$^{\dagger}$ & 0.740 (0.174) & $-$2.959 (0.082) & 0.885 (0.285) & $-$3.136 (0.140) \\
\addlinespace[2.5pt]
Expected & -- & -- & -- & $-$3.18 \\
\addlinespace
\multicolumn{5}{@{}l}{\textit{eICU}} \\
GRU-D & 0.874 (0.080) & $-$2.183 (0.178) & 0.862 (0.082) & $-$2.268 (0.166) \\
GRU-D+Aug & 0.928 (0.051) & $-$2.310 (0.144) & 0.824 (0.123) & $-$2.370 (0.166) \\
Aug-GRU & 0.912 (0.087) & $-$2.319 (0.134) & 0.802 (0.078) & $-$2.390 (0.109) \\
GRU-REx & 0.865 (0.056) & $-$2.057 (0.266) & 0.917 (0.165) & $-$2.133 (0.308) \\
Aug-REx-GRU & 0.884 (0.033) & $-$2.156 (0.163) & 0.875 (0.067) & $-$2.229 (0.154) \\
Aug-Transformer & 0.919 (0.075) & $-$2.186 (0.070) & 0.879 (0.050) & $-$2.241 (0.067) \\
\addlinespace[2.5pt]
RAINDROP & 0.933 (0.059) & $-$2.192 (0.084) & 0.970 (0.098) & $-$2.228 (0.097) \\
PrimeNet$^{\dagger}$ & 0.921 (0.015) & $-$2.313 (0.032) & 0.844 (0.036) & $-$2.369 (0.037) \\
ViTST$^{\dagger}$ & 1.749 (0.667) & $-$1.521 (0.642) & 2.153 (1.013) & $-$1.669 (0.367) \\
SAITS+GRU$^{\dagger}$ & 0.893 (0.048) & $-$2.194 (0.120) & 0.888 (0.100) & $-$2.262 (0.132) \\
\addlinespace[2.5pt]
Expected & -- & -- & -- & $-$2.28 \\
\bottomrule
\end{tabular*}
\end{table}

\vspace{5pt}

\clearpage
\section{Supplementary figures}

\begin{figure}[H]
\centering
\includegraphics[scale=1.12,trim=0 33.5 341 0,clip]{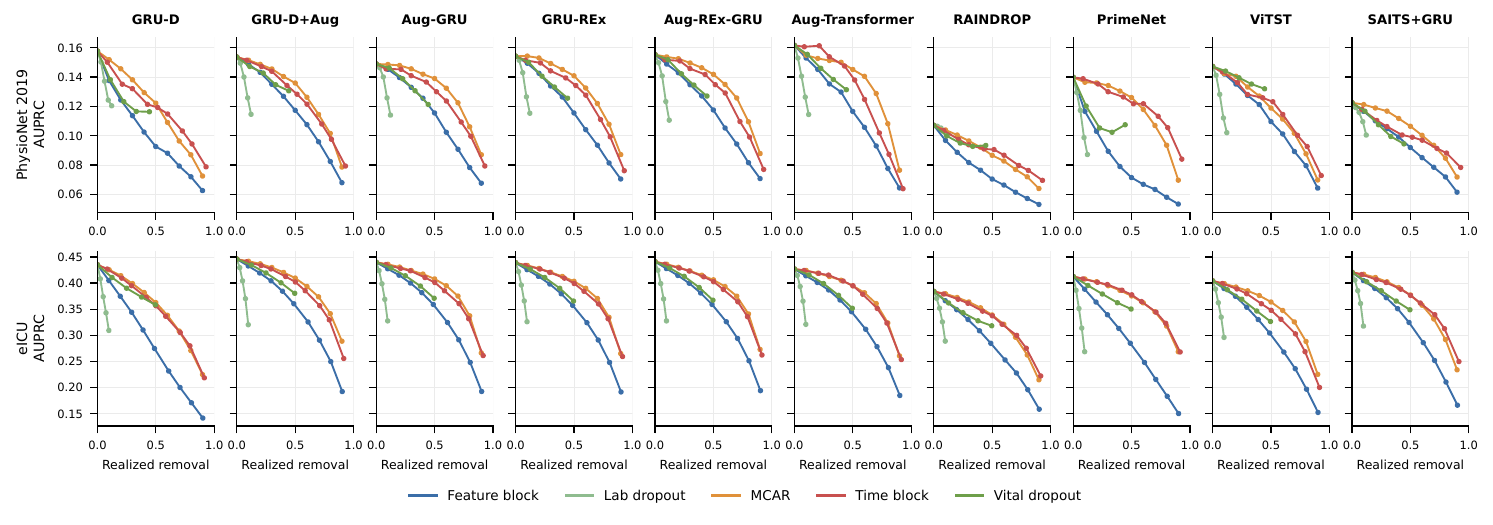}\\[2pt]
\includegraphics[scale=1.12,trim=0 21.5 675.6 0,clip]{figures/Supplementary_Figure_S1_auprc_vs_realized_removal.pdf}\includegraphics[scale=1.12,trim=376.5 21.5 0 0,clip]{figures/Supplementary_Figure_S1_auprc_vs_realized_removal.pdf}\\[1pt]
\includegraphics[scale=1.12,trim=190 5 190 226.5,clip]{figures/Supplementary_Figure_S1_auprc_vs_realized_removal.pdf}
\caption{AUPRC against the realized removal fraction (Supplementary Table~\ref{tab:S3}) for each pipeline and family. The first point of every curve is the clean test set.}
\label{fig:realized}
\end{figure}

\clearpage
\begin{figure}[H]
\centering
\includegraphics[width=1\textwidth]{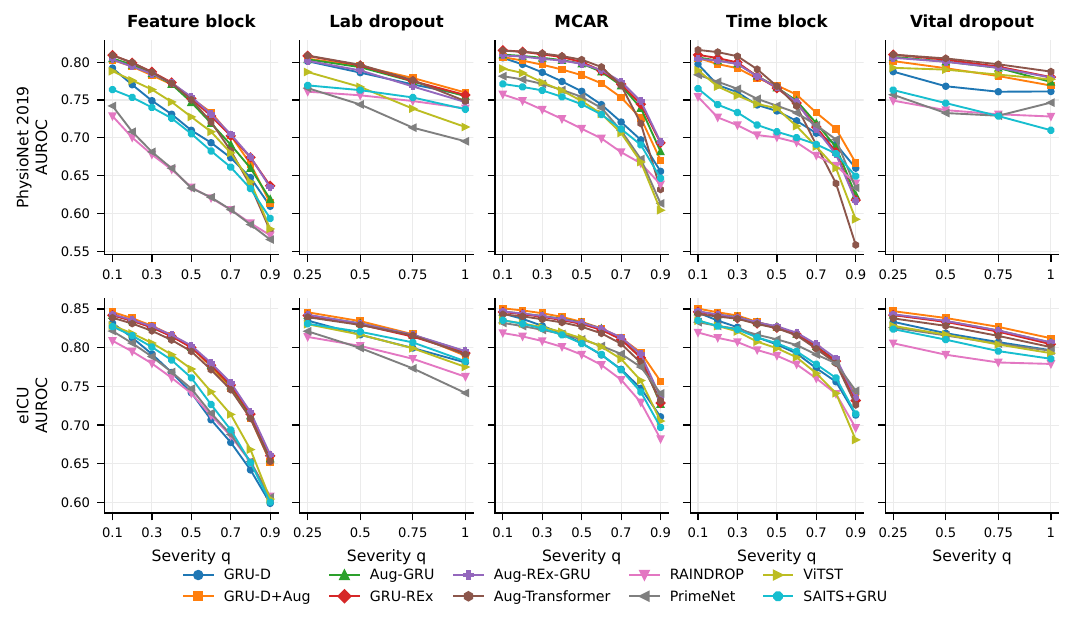}
\caption{AUROC severity-response profiles for the five measurement-loss families.}
\label{fig:auroc}
\end{figure}

\vspace{12pt}

\begin{figure}[H]
\centering
\includegraphics[width=1\textwidth]{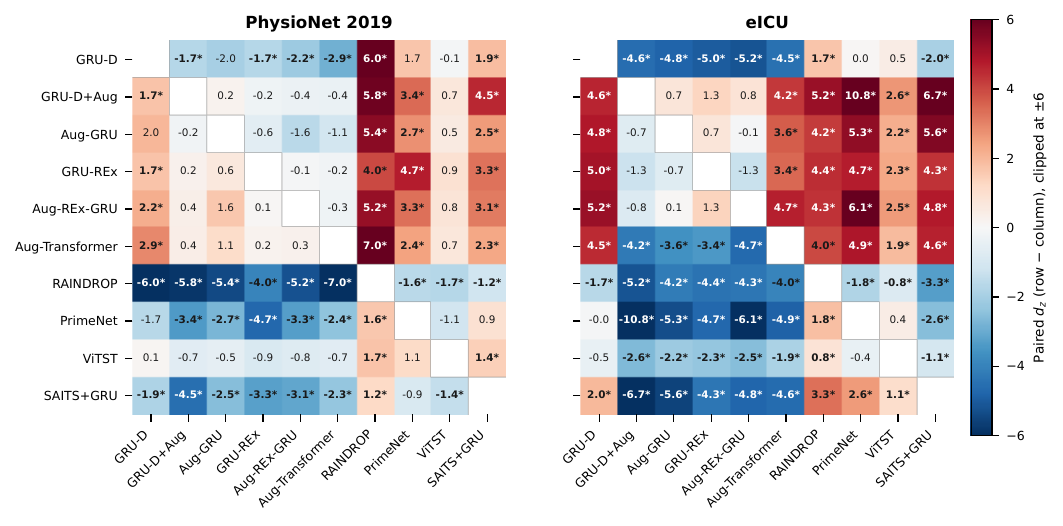}
\caption{Pairwise $d_z$ for mean-stress AUPRC (row pipeline minus column pipeline). Colours are clipped at $\pm6$. With five replicates, magnitudes are imprecise; signs and the bootstrap intervals are the basis for inference. An asterisk and bold type mark contrasts whose simultaneous 95\% bootstrap interval excludes zero (Supplementary Table~\ref{tab:S5}).}
\label{fig:effect}
\end{figure}

\vspace{12pt}

\clearpage
\begin{figure}[H]
\centering
\includegraphics[width=1\textwidth]{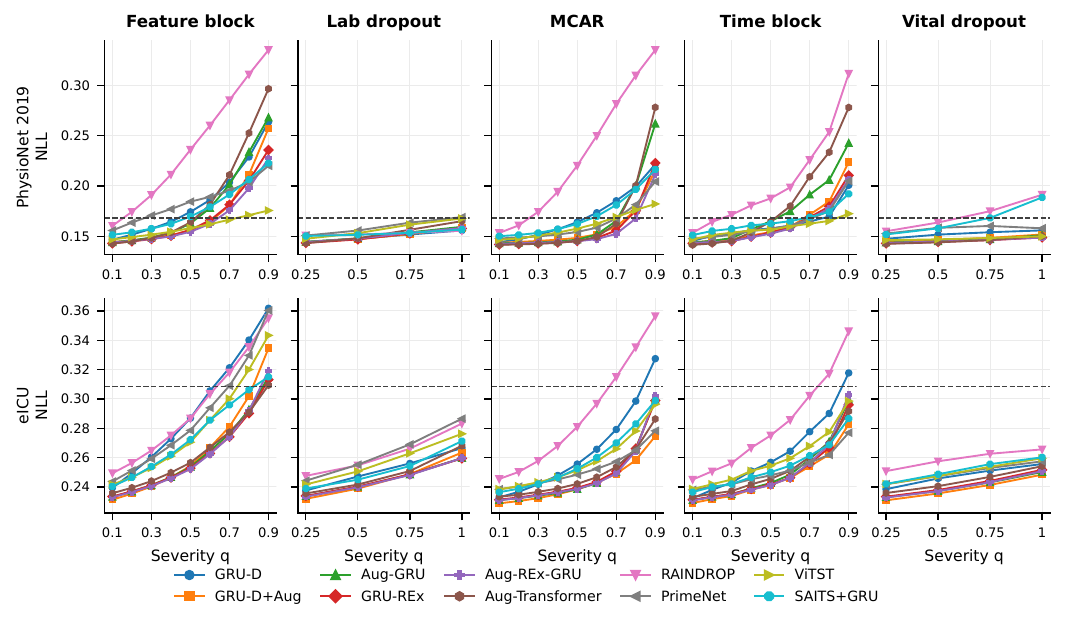}
\caption{NLL severity-response profiles under the common Platt map. The dashed line is $\mathrm{NLL}_0$.}
\label{fig:nll_platt}
\end{figure}

\vspace{12pt}

\begin{figure}[H]
\centering
\includegraphics[width=1\textwidth]{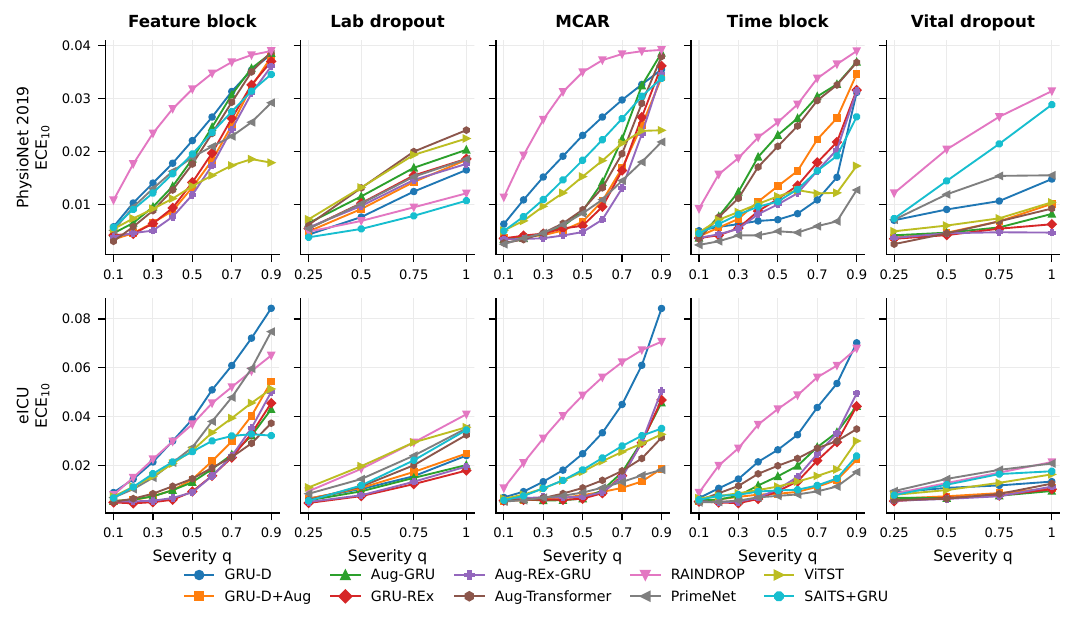}
\caption{ECE$_{10}$ severity-response profiles under the common Platt map.}
\label{fig:ece_platt}
\end{figure}

\vspace{12pt}

\clearpage
\begin{figure}[H]
\centering
\includegraphics[width=1\textwidth]{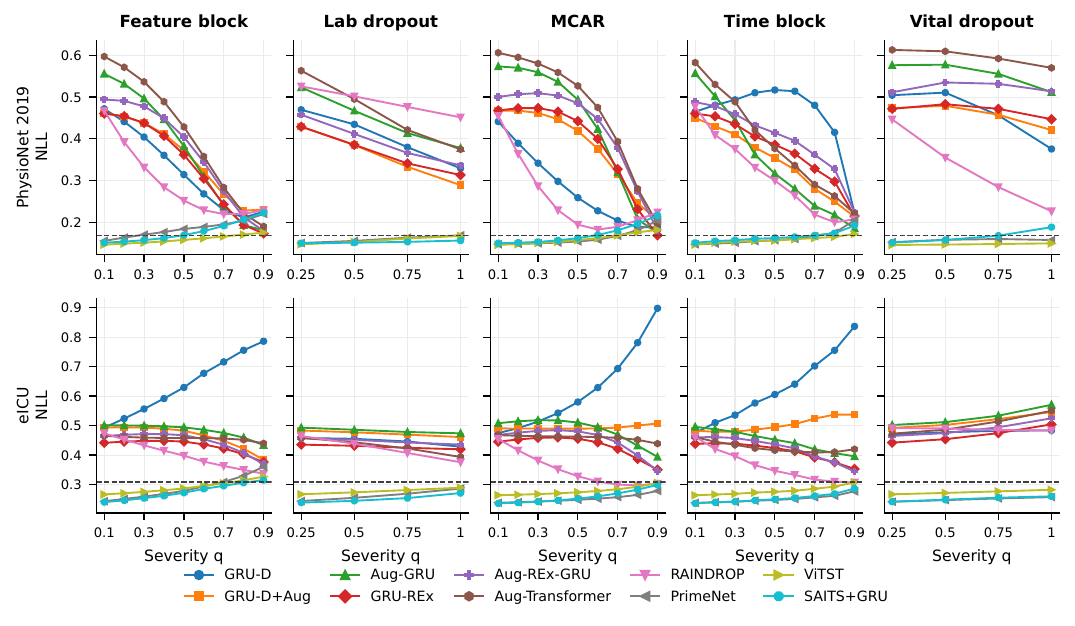}
\caption{NLL severity-response profiles in each pipeline's native probability pathway. The dashed line is $\mathrm{NLL}_0$.}
\label{fig:nll_native}
\end{figure}

\vspace{12pt}

\begin{figure}[H]
\centering
\includegraphics[width=1\textwidth]{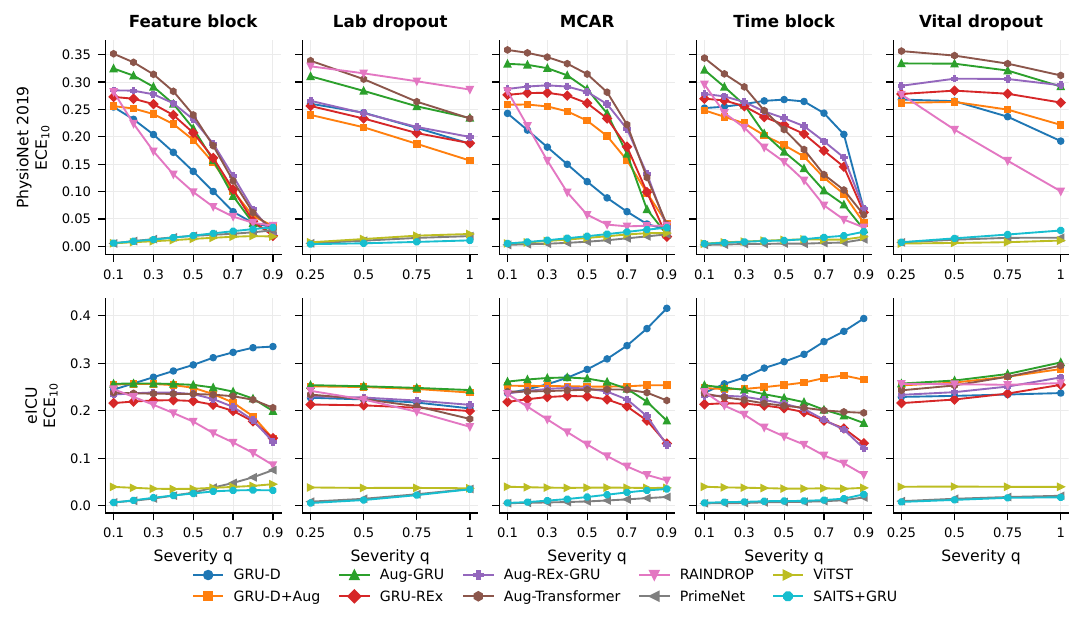}
\caption{ECE$_{10}$ severity-response profiles in each pipeline's native probability pathway. The decline for uncalibrated pipelines on PhysioNet 2019 does not mean that the probabilities improve (main Section~\ref{sec:res_rq3}).}
\label{fig:ece_native}
\end{figure}

\vspace{12pt}

\end{document}